\documentclass[10pt,twocolumn,letterpaper]{article}

\usepackage[pagenumbers]{cvpr} %

\definecolor{cvprblue}{rgb}{0.21,0.49,0.74}
\usepackage[pagebackref,breaklinks,colorlinks,allcolors=cvprblue]{hyperref}

\def\confName{CVPR}
\def\confYear{2027}

\usepackage{multirow}
\usepackage{booktabs}
\usepackage{graphicx}
\usepackage{newtxtext,newtxmath}
\usepackage{caption}

\usepackage{xcolor}
\definecolor{darkred}{RGB}{139,0,0}

\definecolor{tablegray}{RGB}{128,128,128}

\makeatletter
\long\def\grayrow#1\\{%
  \grayrow@cells#1&\grayrow@stop
  \\%
}
\long\def\grayrow@cells#1&#2\grayrow@stop{%
  \textcolor{tablegray}{#1}%
  \if\relax\detokenize{#2}\relax
    \expandafter\@gobble
  \else
    \expandafter\@firstofone
  \fi
  {&\grayrow@cells#2\grayrow@stop}%
}
\makeatother

\usepackage{arydshln}
\usepackage[capitalize,noabbrev]{cleveref}

\definecolor{mycol2}{HTML}{7E6A60}
\usepackage[most]{tcolorbox}
\usepackage{markdown}
\definecolor{promptorange}{RGB}{255, 153, 51} 

\newtcolorbox{promptbox}{
    colback=mycol2!10!white,           %
    colframe=mycol2!70!white,     %
    arc=8pt,                 %
    boxrule=0.8pt,           %
    left=10pt,               %
    right=10pt,              %
    top=10pt,                %
    bottom=10pt,             %
    upperbox=visible,
}

\newtcolorbox{mytocbox}[1][]{
    colback=mycol2!10!white,           %
    colframe=mycol2!70!white,  %
  title={Appendix Content},          %
  arc=2mm,                 %
  boxrule=1pt,             %
  #1
}

\title{\raisebox{-0.2cm}{%
  \includegraphics[
    width=0.07\textwidth,
    trim=0cm 0.1cm 0.2cm 0cm,
    clip
  ]{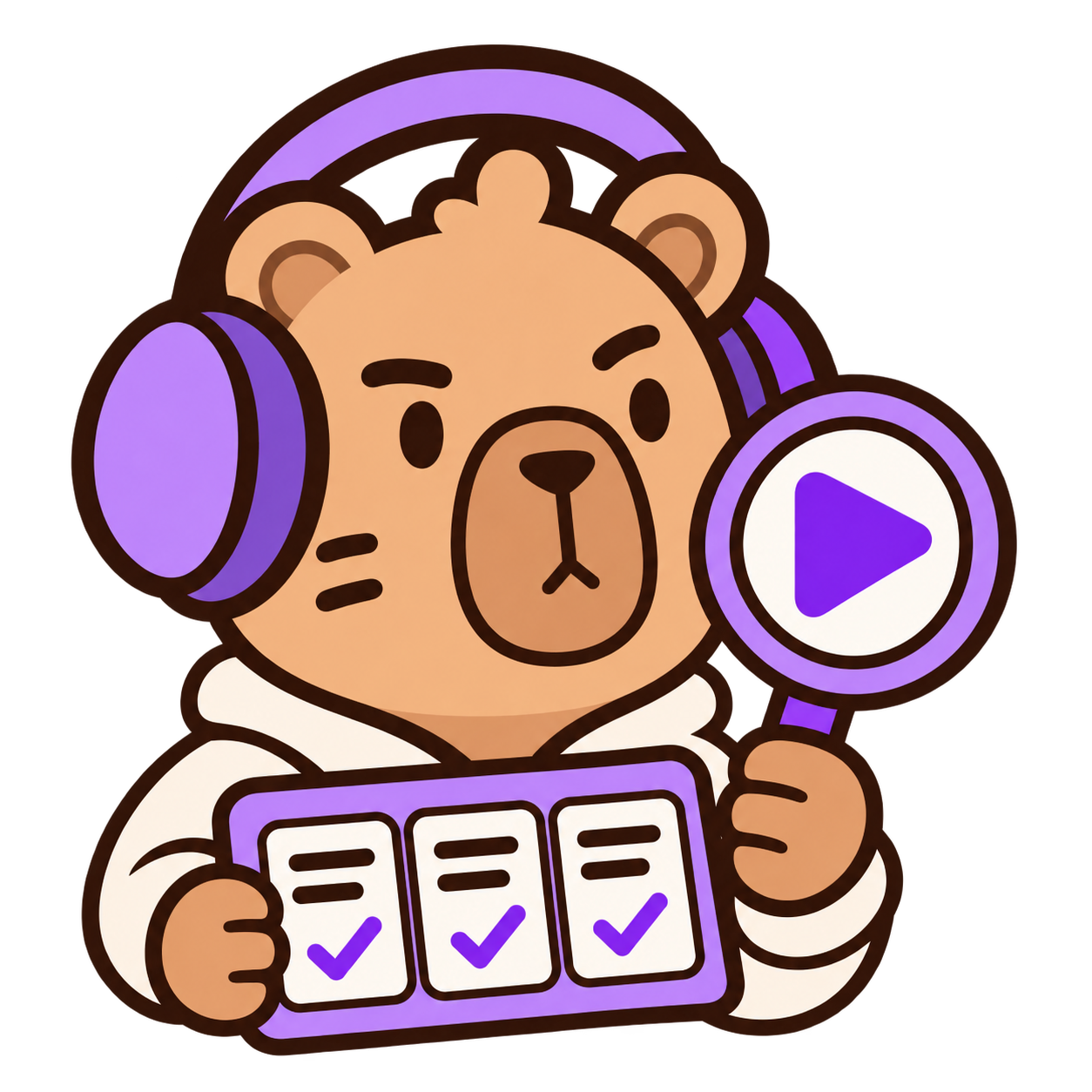}}\emph{ParaOmniAgent}: Towards Native Omnimodal Agent with Active Tool Use and Parallel Collaboration}

\author{
    Keda Tao\textsuperscript{1,2,3,$^\dagger$,$^\ddagger$},\quad Yuxuan Wang\textsuperscript{3,$^\dagger$},\quad Zhenghao Xing\textsuperscript{4},\quad  Minghao Han\textsuperscript{5,3,$^\ddagger$},\quad Wenjie Du\textsuperscript{2} \\ Qize Yang\textsuperscript{3},\quad Yunfei Chu\textsuperscript{3},\quad Yangze Li\textsuperscript{3},\quad Pheng-Ann Heng\textsuperscript{4},\quad Jin Xu\textsuperscript{3},\quad Huan Wang\textsuperscript{2,$^*$} \\[0.3em]
    Zhejiang University\textsuperscript{1} \quad
    Westlake University\textsuperscript{2} \quad
    Alibaba Token Hub, Alibaba Group\textsuperscript{3} \\
    CUHK\textsuperscript{4} \quad
    Fudan University\textsuperscript{5} \\
    \textcolor{magenta}{\tt{ \url{https://kd-tao.github.io/ParaOmniAgent/}}}
}

\begin{document}
\twocolumn[{
\renewcommand\twocolumn[1][]{#1}
\maketitle
\begin{center}
\centering
\vspace{-9mm}
\captionsetup{font={small}, skip=3pt}
\includegraphics[width=1\linewidth]{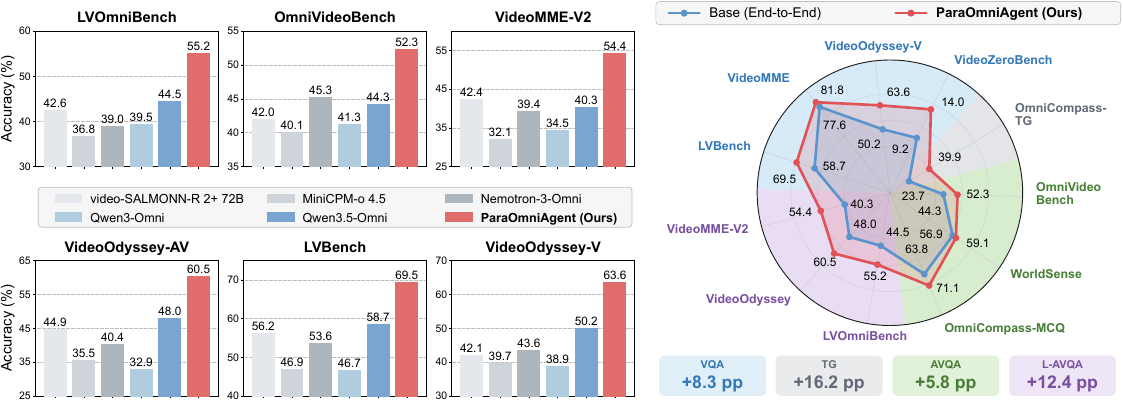}
\captionof{figure}{
\textbf{We introduce \textit{ParaOmniAgent}, a native omnimodal agent for video understanding.}
We compare ParaOmniAgent with representative omnimodal large language models (OmniLLMs) and evaluate its performance gains over the end-to-end baseline on several benchmarks.
ParaOmniAgent \emph{consistently outperforms} the end-to-end baseline by \emph{5.8 to 16.2} percentage points across four task categories: video reasoning (VQA), audio-visual reasoning (AVQA), long-form audio-visual reasoning (L-AVQA), and temporal grounding (TG).
}
\label{fig:teaser}
\vspace{-1mm}
\end{center}
}]

\begin{abstract}

Long-form video understanding requires localizing and integrating sparse evidence within a constrained context budget, where passive perception offers limited flexibility for acquiring query-relevant observations.
Although video agents inspired by ``thinking with images'' introduce interactive visual tools, many still rely on coarse initial frame scans to localize candidate regions, which has challenged the resolution of the fundamental trade-off between temporal coverage and sampling density.
To this end, we introduce \textbf{ParaOmniAgent}, a native omnimodal agent that synergizes active media exploration with parallel sub-agent delegation.
ParaOmniAgent actively interrogates audio-visual streams, dynamically modulating sampling density and spatial resolution according to reasoning demands while retaining directly acquired raw media for cross-round reasoning.
To alleviate the context memory bottleneck, we design a \textbf{SubAgent} tool that executes delegated subtasks in parallel within isolated contexts, guided by task-specific prompts from the main agent, and returns concise textual findings.
To operationalize this framework, we couple mixed agentic supervised fine-tuning with \textbf{Joint Main--Sub Group Sequence Policy Optimization (JMS-GSPO)}.
By propagating trajectory-level advantages from the main agent, JMS-GSPO jointly optimizes main agent orchestration and sub-agent perception without requiring auxiliary subtask rewards.
Extensive experiments demonstrate that ParaOmniAgent achieves state-of-the-art performance, consistently outperforming the agentic and static models.
Compared with the end-to-end baseline, ParaOmniAgent delivers average absolute gains of 8.3, 16.2, 5.8, and 12.4 percentage points on the VQA, TG, AVQA, and L-AVQA tasks, respectively, while using fewer total tokens.

\renewcommand{\thefootnote}{\fnsymbol{footnote}}
\makeatletter
\renewcommand{\@makefntext}[1]{%
  \parindent 1em\noindent
  \hbox to 1.8em{#1\hss}} %
\makeatother
\footnotetext[3]{$^\dagger$Equal Contribution.}
\footnotetext[3]{$^\ddagger$Work done as an intern at Qwen Team, Alibaba Token Hub.}
\footnotetext[1]{$^*$Corresponding Authors: Huan Wang (\texttt{wanghuan@westlake.edu.cn})}

\end{abstract}
    
\section{Introduction}
\label{sec:intro}

Recent advances in omnimodal large language models (OmniLLMs) have enabled increasingly sophisticated visual and auditory reasoning~\cite{xu2025qwen3,team2026qwen3,ye2025omnivinci,team2025longcat,ai2025ming,thinkingmachines2026interactionmodels,cui2026minicpm,deshmukh2026nemotron,li2026video,xu2025qwen2}.
This progress marks a pivotal stride toward artificial general intelligence, enabling models to perceive and interpret the world across diverse modalities.
However, existing models predominantly rely on passive perception via predefined sampling or fixed-window streams, offering limited flexibility to adapt input acquisition to specific inference demands dynamically. 
Concurrently, computational overhead scales linearly with spatiotemporal data input, and key evidence is typically sparse~\cite{shao2025survey,xing2026native}.
This renders passive end-to-end processing prohibitively challenging and impedes an effective \emph{cost-fine-grained trade-off} in long-form video reasoning, posing a critical bottleneck for artificial general intelligence development.

To mitigate these issues, extensive research has focused on developing efficient token representations~\cite{tao2025omnizip,ding2026omnisift,feng2026visionweave,tao2025dycoke,wang2026earlytom}, effective sampling strategies~\cite{tang2025adaptive,tang2026tspo,qu2025does}, advanced memory management, or online input~\cite{tian2026roma,sun2026omnimem,zhao2026realtime}.
While these approaches partially alleviate computational burdens, they face challenges in addressing the fundamental limitations inherent to passive end-to-end paradigms. 
Recently, researchers have explored visual agents based on the ``thinking with images'' paradigm, which integrates visual transformation tools (e.g., zooming or cropping tools)~\cite{zhang2026thinking,yang2026longvt,chen2026omnireasoner,shen2025zoom,rasheed2025video,ding2026videozoomer,wang2026omniseek,meng2026open,yang2026paravt}. 
However, because they still rely on an initial sparse scan to determine ``\emph{where to look}'', inference performance remains constrained by the trade-off between video length and sampling density.
Other approaches utilize LLMs as controllers to invoke modality-specific tools; however, decoupling reasoning from perception introduces a severe information bottleneck~\cite{wang2024videoagent,tao2025omniagent,zhu2026omnirag,wang2023lifelongmemory,ma2025drvideo,yang2025vca,wang2025videotree,fan2024videoagent,zhang2026deep,long2026seeing,chen2025lvagent,zhang2026orchestra}. 
Meanwhile, early explorations into fully active omnimodal agentic reasoning are constrained by finite context windows, which have difficulty accommodating multiple rounds of multimodal tokens, forcing models to rely solely on text-based observations as an intermediate medium~\cite{xing2026native}. 
Therefore, enabling models to genuinely learn ``\emph{how to look}'', and consequently scale inference to videos lasting several hours within a \emph{limited context}, remains an open challenge.

In that case, we propose \textbf{ParaOmniAgent}, a native omnimodal agent with full active tool calling and parallel collaboration.
Conditioned on the query and accumulated evidence, the agent actively selects whether to inspect video frames, attend to audio, or examine audio-visual clips.
ParaOmniAgent retains the acquired \emph{raw media observations within} the multimodal context to support subsequent fine-grained analysis and cross-round evidence integration. 
To alleviate the context bottleneck induced by continuous exploration, we introduce a \textbf{\emph{SubAgent Tool}}, which enables the main agent to delegate independently tractable subtasks in \emph{parallel}.
Each sub-agent receives the designated media inputs and task instructions from the main agent, executes its analysis within an isolated context, and returns concise textual findings for subsequent decision-making.
Concurrently, we design a cost-aware media access mechanism that empowers the agent to dynamically modulate frame \emph{sampling density} and \emph{resolution} based on reasoning demands, thereby regulating perceptual granularity and computational overhead.

To operationalize this framework, we devise a two-stage training paradigm.
First, we perform \emph{mixed agentic supervised fine-tuning} (SFT) on a curated mixture of multi-turn agentic trajectories and single-turn sub-agent perception samples.
In the subsequent RL stage, naively applying policy exclusively to main agent trajectories optimizes tool invocation and delegation, yet leaves sub-agent responses unoptimized by the policy objective.
To bridge this gap, we propose \emph{Joint Main–Sub Group Sequence Policy Optimization \textbf{(JMS-GSPO)}}, an algorithm that jointly optimizes main-agent decision-making and sub-agent perception via selective advantage inheritance.
Specifically, sampled sub-agent trajectories inherit the group-relative advantages of their parent main trajectories and are directly integrated into the policy optimization objective alongside main agent rollouts. 
This enables the unified backbone to simultaneously refine both high-level orchestration and low-level perception from sparse, task-level outcome rewards, circumventing the need for handcrafted intermediate rewards for individual sub-agent outputs.

\begin{figure*}
\centering
\captionsetup{font={small}, skip=0pt}
\includegraphics[width=1\linewidth]{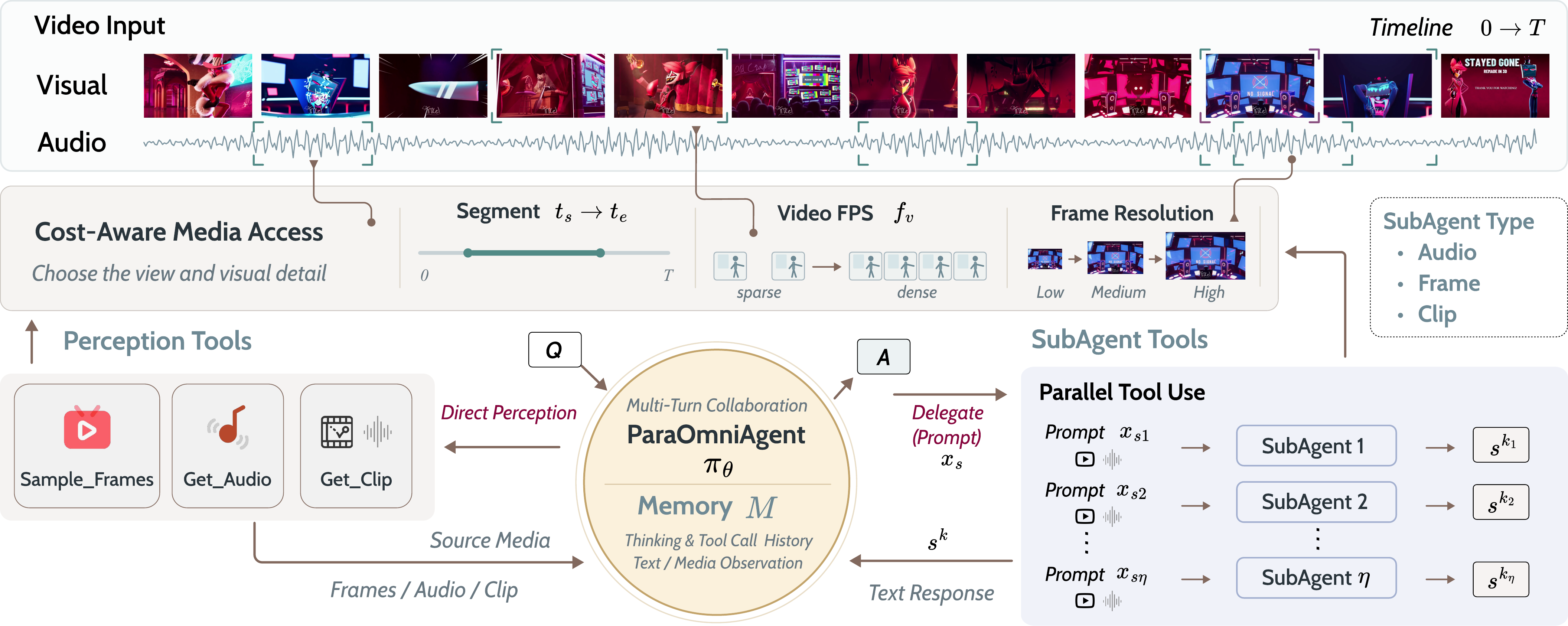}
\vspace{-2mm}
\caption{
\textbf{Overall framework of the proposed ParaOmniAgent.} 
ParaOmniAgent operates within a \emph{Thought–Action–Observation} loop, actively invoking direct perception tools or dispatching parallel sub-agents. 
For direct perception, acquired raw media observations are directly retained within the multimodal context to support subsequent perception and cross-round reasoning. 
Conversely, when utilizing the \emph{SubAgent Tool}, the main agent formulates task-specific prompts to guide localized analysis and receives only concise textual responses in return. 
To regulate media acquisition, we employ a \emph{cost-aware access} mechanism, empowering the model to dynamically modulate frame sampling density and spatial resolution according to real-time reasoning demands. 
} 
\label{fig-main-framework-agent}
\vspace{-4mm}
\end{figure*}

By synergizing active tool calls and parallel execution, ParaOmniAgent dynamically allocates perceptual and reasoning resources on demand within a limited context, simultaneously achieving \emph{high accuracy and efficiency} in long-form video understanding.
Our contributions in this work are summarized as follows:
\begin{itemize}[itemsep=2pt]
    \item We introduce \textbf{ParaOmniAgent}, a native omnimodal agent that synergizes active tool invocation with parallel sub-agent delegation. By retaining raw media observations for cross-round reasoning and dynamically adapting sampling density and resolution to inference demands, ParaOmniAgent genuinely learns ``\emph{how to look}'' at video content. Consequently, it enables complex reasoning about videos in several tasks within a constrained context budget.
    \item We devise a two-stage training paradigm that integrates mixed agentic SFT with \emph{JMS-GSPO}, a novel algorithm for the joint optimization of main-agent orchestration and sub-agent perception. JMS-GSPO directly optimizes both roles exclusively from sparse, task-level outcome feedback, obviating the need for crafted intermediate rewards.
    \item Experimental results demonstrate that our ParaOmniAgent achieves new SoTA performance, outperforms the end-to-end baseline across all evaluation settings, with less total token usage, achieving average absolute gains of \emph{8.3, 16.2, 5.8, and 12.4 percentage points} in VQA, TG, AVQA, and L-AVQA, respectively, as shown in \cref{fig:teaser}.
\end{itemize}

\section{Related Work}
\label{sec:rel}

\subsection{Omnimodal Large Language Models}

Omnimodal large language models (OmniLLMs) integrate text, images, video, and audio within unified architectures, enabling increasingly sophisticated audio-visual understanding and interaction~\citep{fu2025vita,li2025baichuan,ai2025ming,xu2025qwen2,bai2026humanomni,xu2025qwen3,cui2026minicpm,team2025longcat,tong2025interactiveomni,team2026qwen3,thinkingmachines2026interactionmodels,deshmukh2026nemotron,minimind-o-report,ye2025omnivinci,sun2025videosalmonno1,chen2026omnivideo,yan2026omni,lin2026omnireasoning,han2026omni2web}.
Models including the Gemini series, MiMo-V2.6-Pro~\citep{qiao2026mimo}, and Qwen3.5-Omni-Plus~\citep{team2026qwen3} demonstrate strong cross-modal reasoning and long-context understanding.
Models such as Qwen3-Omni~\citep{xu2025qwen3}, video-SALMONN-R 2+~\citep{tang2025video}, Nemotron-3-Omni~\citep{deshmukh2026nemotron}, and MiniCPM-o~\citep{cui2026minicpm} further advance unified audiovisual modeling, enabling joint perception and reasoning over visual and auditory inputs.
However, conventional inference paradigms predominantly rely on predefined sampling, failing to adapt media acquisition to query-specific demands as sparse evidence and fine-grained reasoning exacerbate the cost-accuracy trade-off.
ParaOmniAgent complements these foundational advances via cost-aware active perception and parallel sub-agent delegation, empowering an OmniLLM to selectively acquire and synthesize audio-visual evidence within a constrained context budget.

\subsection{Agentic Video Understanding}

Benefiting from recent advances in agentic AI and reinforcement learning (RL), agentic video understanding paradigms conduct analysis through iterative evidence acquisition, tool invocation, and multi-step reasoning.
One dominant stream of research follows the ``thinking with images'' paradigm, wherein reasoning is augmented with visual manipulations such as frame inspection, cropping, and zooming~\cite{zhang2026thinking,yang2026longvt,chen2026omnireasoner,shen2025zoom,rasheed2025video,ding2026videozoomer,wang2026omniseek,meng2026open,yang2026paravt,liu2026videotemp,zeng2026video}.
While these operations facilitate fine-grained analysis of sampled observations, they remain constrained by the inherent trade-off between initial temporal localization density and video duration.
Another prominent category employs LLMs as controllers to orchestrate modality-specific perception and retrieval tools~\cite{wang2024videoagent,tao2025omniagent,zhu2026omnirag,wang2023lifelongmemory,ma2025drvideo,yang2025vca,wang2025videotree,fan2024videoagent,zhang2026deep,long2026seeing,chen2025lvagent,zhang2026orchestra,lin2026videoseek}.
Although this modular architecture enables flexible task decomposition, decoupling perception from reasoning via intermediate text captions or summaries creates an information bottleneck that obscures fine-grained audio-visual details.
Initial explorations on native omnimodal agents have unified perception and reasoning within a single model. 
However, retaining raw media across multiple reasoning rounds incurs a prohibitive context window overhead, motivating compact textual representations for subsequent inference~\cite{xing2026native,zhu2026omnirag}.
To overcome these limitations, ParaOmniAgent synergizes native audio-visual exploration with parallel task delegation.
We directly retain raw media observations for cross-round reasoning, while delegating localized analysis to sub-agents operating in isolated contexts and synthesizing their textual findings for global decision-making.
Collectively, these mechanisms adaptively allocate perceptual and reasoning resources within a constrained context budget, enabling fine-grained long-form video understanding.

\begin{figure*}[t]
\centering
\captionsetup{font={small}, skip=0pt}
\includegraphics[width=1\linewidth]{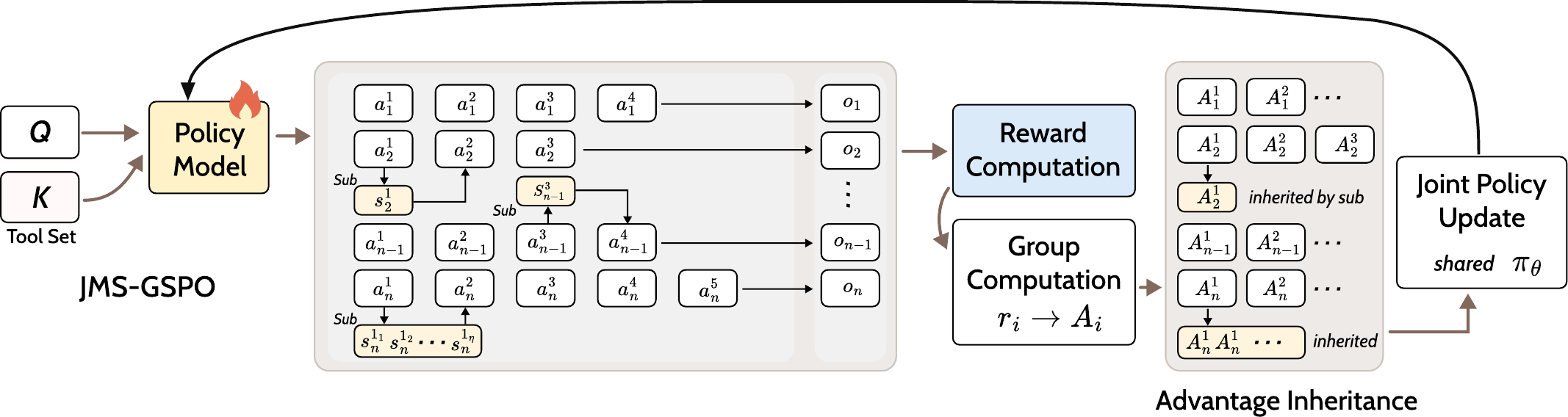}
\vspace{-2mm}
\caption{
\textbf{Joint Main-Sub Group Sequence Policy Optimization (JMS-GSPO) for our proposed ParaOmniAgent.}
The sub-agent trajectory inherits positive group-relative advantages computed from the main agent trajectory rewards. This enables joint optimization of main-agent decision-making and sub-agent perception using shared policy parameters.
}

\label{fig-rl}
\vspace{-2mm}
\end{figure*}

\section{ParaOmniAgent}
\label{sec:med}

ParaOmniAgent effectively executes complex video reasoning by synergizing active tool calls with parallel sub-agent collaboration, as illustrated in \cref{fig-main-framework-agent}. 
This design empowers the model to genuinely learn how to exploit multimodal cues for complex video reasoning within a constrained context budget. 
To instantiate this capability, ParaOmniAgent is trained via a two-stage paradigm comprising agentic SFT (\cref{sec:3_t_sft}) and joint agentic RL (\cref{sec:3_t_rl}).

\subsection{Main Agentic Design}

Given a video input $\mathcal{V}$ and a query $q$, ParaOmniAgent iteratively acquires evidence, delegates subtasks, and integrates observations to produce an answer.
As illustrated in Fig.~\ref{fig-main-framework-agent}, a shared native OmniLLM supports both main agent orchestration and sub-agent perception.
We formulate interaction with the video as an episodic partially observable Markov decision process.
At step $k$, its multimodal memory $\mathcal{M}_k$ contains the query, previous reasoning and tool calls, and accumulated observations.
The policy generates a reasoning trace $z_k$ followed by an action $a_k$:
\begin{equation}
    (z_k,a_k)
    \sim
    \pi_\theta(\cdot\mid\mathcal{M}_k).
    \label{eq:main_policy}
\end{equation}
The reasoning trace identifies evidentiary gaps and guides the selection of the subsequent action: invoking direct perception, delegating a batch of parallel subtasks, or terminating the loop to output a final answer.

\vspace{0.2em}
\noindent \textbf{Direct Perception.}
Direct perception is supported by three tools: \texttt{Sample\_Frames} retrieves visual frames, \texttt{Get\_Audio} extracts audio segments, and \texttt{Get\_Clip} provides synchronized audio-visual clips.
Specifically, the agent designates a temporal interval $[t_s,t_e]$ alongside a frame sampling rate $f_v$ and spatial resolution $\rho$.
Incorporating these parameters directly into the action space allows the agent to jointly determine the temporal location, modality, and perceptual granularity of each observation.

\vspace{0.2em}
\noindent \textbf{Parallel Sub-Agent Delegation.}
For each subtask, the main agent selects a sub-agent type (\texttt{Frame}, \texttt{Audio}, or \texttt{Clip}) and provides a task prompt $x_{k,j}$ together with the corresponding media-access parameters described above.
Each sub-agent uses the same model parameters $\theta$ and generates a textual response within its own context based on media input $v_{k,j}$:
\begin{equation}
    s_{k,j}
    \sim
    \pi_\theta(\cdot\mid x_{k,j},v_{k,j}),
    \qquad j=1,\ldots,\eta,
    \label{eq:subagent_response}
\end{equation}
where $\eta$ denotes the number of sub-agents invoked in parallel at the current decision step.
The main agent thereby governs both subtask formulation and the perceptual scope of media allocated to each sub-agent.
The designated media observations remain confined to the isolated context of the sub-agent, whereas only concise textual findings are returned to the main agent for subsequent decision-making.

\vspace{0.2em}
\noindent \textbf{Multimodal Memory.}
After a nonterminal action, the returned observation $o_k$ is appended to the main agent's interaction history:
\begin{equation}
    \mathcal{M}_{k+1}
    =
    \mathcal{M}_k
    \oplus
    (z_k,a_k,o_k),
    \label{eq:memory_update}
\end{equation}
For direct perception, $o_k$ contains the requested raw media, represented by its token representation.
For parallel delegation, $o_k$ contains the textual responses $(s_{k,1},\ldots,s_{k,\eta})$.

\subsection{Mixed Agentic Supervised Fine-Tuning}
\label{sec:3_t_sft}

We initialize ParaOmniAgent via mixed agentic supervised fine-tuning (SFT), jointly supervising both main-agent orchestration and sub-agent perception within a unified backbone.
The curated training corpus integrates multi-turn agentic trajectories with single-turn multimodal subtask samples, mirroring the two complementary roles inherent to our framework.

\vspace{0.2em}
\noindent \textbf{Data preparation.}
We first construct the agentic training dataset by curating samples from LongVideo-Reason~\cite{chen2026scaling}, LongVALE~\cite{geng2025longvale}, Inf-Stream~\cite{xu2026streamingvlm}, and CinePile~\cite{rawal2024cinepile}, supplemented with our self-annotated audio-visual QA pairs.
Each main agent trajectory adheres to our proposed tool invocation and reasoning paradigm, encompassing direct media access, parallel sub-agent delegation, and evidence integration for final answer generation. 
Within these trajectories, sub-agent outputs are recorded exclusively as concise textual observations, omitting their intermediate media states.
We subsequently extract single-turn sub-agent training samples from the delegated subtasks embedded within these trajectories.

\vspace{0.2em}
\noindent \textbf{Quality Control.}
To ensure high data fidelity, we subject all candidate trajectories to a rigorous two-stage filtering pipeline.
First, we perform rule-based verification to validate final answer accuracy, adherence to output formatting, and syntactic tool-call validity.
Second, we employ an evaluator to assess overall trajectory quality, filtering out instances containing perceptual hallucinations or unsubstantiated reasoning.
This secondary assessment specifically aims to remove trajectories with potentially flawed or weakly supported intermediate reasoning.
For sub-agent training data, we primarily filter out samples with hallucinated responses or misaligned timestamps.
After filtering, we retain 34K trajectories across MCQ, TG, and OpenQA. 
We combine these trajectories with 27K single-turn sub-agent samples for SFT.

\subsection{Joint Agentic Reinforcement Learning}
\label{sec:3_t_rl}

To improve long-horizon video reasoning, we further optimize ParaOmniAgent using reinforcement learning.
We introduce \emph{Joint Main--Sub Group Sequence Policy Optimization (JMS-GSPO)} to jointly optimize main-agent decision-making and sub-agent perception using verifiable task feedback~\cite{zheng2025group}.
Formally, for each video question pair, we sample a group of $N$ trajectories, $\mathcal{G}=\{\tau_i\}_{i=1}^{N}$, from the behavior policy $\pi_{\theta_{\mathrm{old}}}$. Each trajectory comprises a main-agent rollout and its associated sub-agent responses.

\vspace{0.2em}
\noindent \textbf{Reward Design.}
We define a verifiable task reward that measures answer quality and protocol compliance:
\begin{equation}
r_i^{\mathrm{task}} =
\begin{cases}
\alpha+(1-\alpha)\mathbf{1}[\hat{y}_i=y],
& \text{valid MCQ},\\
\alpha+(1-\alpha)\operatorname{IoU}(\hat{y}_i,y),
& \text{valid TG},\\
0, & \text{otherwise},
\end{cases}
\label{eq:task_reward}
\end{equation}
where $\hat{y}_i$ and $y$ denote the prediction and ground truth, $\alpha$ is the format reward, and validity requires normal completion with compliant tool calls, arguments, and answer format.
Furthermore, we introduce a group-relative length bonus that favors shorter successful trajectories.
Let $\mathcal{C}$ denote the index set of valid MCQ trajectories with correct answers in a complete rollout group.
We measure trajectory length using $c_i$, the number of tokens in the main trajectory.
The final reward is
\begin{equation}
\begin{aligned}
r_i &= r_i^{\mathrm{task}} + b_i,\\
b_i &=
\begin{cases}
B\,\dfrac{\exp(-\beta c_i/\bar{c})-\exp(-\beta)}
{1-\exp(-\beta)},
& \substack{i\in\mathcal{C},\ |\mathcal{C}|\geq 2,\\
c_i<\bar{c}},\\[6pt]
0, & \text{otherwise},
\end{cases}
\end{aligned}
\label{eq:joint_reward}
\end{equation}
where $B$ bounds the bonus and $\beta$ controls its sensitivity to relative trajectory length.

\begin{figure}[t]
    \centering
    \begin{subfigure}[t]{0.48\linewidth}
        \centering
        \includegraphics[width=\linewidth]{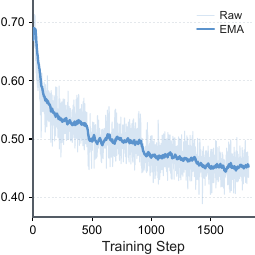}
        \caption{SFT Loss}
        \label{fig:token-a}
    \end{subfigure}%
    \hspace{1mm}
    \begin{subfigure}[t]{0.48\linewidth}
        \centering
        \includegraphics[width=\linewidth]{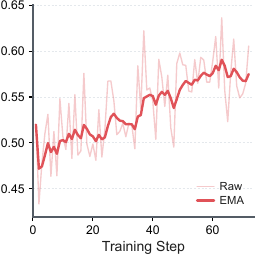}
        \caption{RL Reward}
        \label{fig:token-b}
    \end{subfigure}%
    \vspace{-2mm}
    \caption{\textbf{Training curves of ParaOmniAgent: (a) SFT loss and (b) RL reward.} Light and dark curves indicate raw values and exponential moving averages (EMA), respectively.}
    \label{fig:loss-reward}
    \vspace{-2mm}
\end{figure}

\begin{table*}[t]
\centering
\renewcommand{\arraystretch}{1.2}
\setlength{\tabcolsep}{6pt}
\caption{
\textbf{Main results on audio-visual understanding benchmarks.}
We evaluate ParaOmniAgent on a suite of benchmarks spanning diverse temporal scales.
For OmniVideoBench, we report overall accuracy and accuracy on videos longer than 10 minutes.
For OmniCompass, TG denotes temporal localization, evaluated using intersection over union (IoU) and performance is reported as Text / Text+Image.
\textbf{Bold} and \underline{underlining} indicate the best and second-best results, respectively, among agentic and static models.
$\Delta$ denotes the performance gain relative to the Qwen3.5-Omni-Flash end-to-end baseline.
ParaOmniAgent achieves performance gains across all tasks.
}
\vspace{-2mm}
\captionsetup{skip=4pt}
\resizebox{\textwidth}{!}{%
\begin{tabular}{l *{9}{c}}
\toprule
\multirow{2}{*}{\textbf{Model}}
& \textbf{LVOmniBench}
& \multicolumn{2}{c}{\textbf{OmniVideoBench}}
& \multicolumn{2}{c}{\textbf{VideoMME-V2}}
& \textbf{WorldSense}
& \textbf{VideoOdyssey-AV}
& \multicolumn{2}{c}{\textbf{OmniCompass-AV}} \\

\cmidrule(lr){2-2}
\cmidrule(lr){3-4}
\cmidrule(lr){5-6}
\cmidrule(lr){7-7}
\cmidrule(lr){8-8}
\cmidrule(lr){9-10}

& Avg.
& Overall & Long
& Avg Acc & Non-Lin Score
& Avg.
& Avg.
& MCQ & TG \\
\midrule

\emph{Duration} & 10-90 min & \multicolumn{2}{c}{0-30 min} & \multicolumn{2}{c}{3-35 min} & 0-10 min & 60-255 min & \multicolumn{2}{c}{1-15 min} \\
\midrule

\multicolumn{10}{c}{\textbf{\emph{Proprietary Models}}} \\
\midrule

Gemini-4-Argon
& \grayrow  75.0 & 72.6 & 72.1 & 77.3 & 63.9 & 73.3 & 79.2 & 80.0 / 76.2 & 38.6 / 42.0 \\

Gemini-3.1-Pro
& \grayrow  65.8 & 63.4 & 60.4 & 66.1 & 48.5 & 65.8 & 66.1 & 78.9 / 77.5 & 27.5 / 32.2 \\

MiMO-V2.6-Pro 
& \grayrow  56.8 & 58.3 & 56.1 & 59.1 & 36.5 & 61.8 & 62.4 & 70.0 / 73.1 & 21.5 / 25.5 \\

\midrule

\multicolumn{10}{c}{\textbf{\emph{Agentic Models}}} \\
\midrule

OmniAgent
& 39.1 & 38.8 & 40.9 & 29.9 & 13.3 & 47.2 & 37.1 & 51.5 / 51.4 & 19.1 / 20.6 \\

OmniReasoner
& 33.5 & 35.0 & 33.2 & 29.1 & 12.5 & 47.1 & 27.1 & 48.4 / 48.2 & 6.8 / 4.4 \\

video-SALMONN-R$^3$
& 42.9 & 43.9 & -- & -- & -- & -- & -- & -- & -- \\

\midrule

\multicolumn{10}{c}{\textbf{\emph{Static Models}}} \\
\midrule

video-SALMONN-R 2+ 72B
& 42.6 & 42.0 & 39.7 & \underline{42.4} & \underline{23.2} & 56.4 & 44.9 & 65.4 / \underline{63.7} & 4.5 / 3.9 \\

MiniCPM-o 4.5
& 36.8 & 40.1 & 38.2 & 32.1 & 15.5 & 54.3 & 35.5 & 57.9 / 57.1 & 0.2 / 0.0 \\

Realtime-Venus-Omni
& 38.9 & 39.2 & 35.1 & 32.1 & 15.0 & 54.0 & 37.5 & 47.9 / 44.6 & 1.4 / 1.8 \\

Qwen3-Omni
& 39.5 & 41.3 & 34.0 & 34.5 & 17.4 & 55.9 & 32.9 & 54.6 / 53.3 & 3.1 / 3.9 \\

Nemotron-3-Omni
& 39.0 & \underline{45.3} & \underline{47.1} & 39.4 & 21.8 & 56.4 & 40.4 & 58.0 / 57.8 & 3.3 / 2.8 \\

Qwen3.5-Omni-Flash
& \underline{44.5}
& 44.3 & 43.1
& 40.3 & 22.1
& \underline{56.9}
& \underline{48.0}
& \underline{65.8} / 61.7 & \underline{25.4} / \underline{21.9} \\

\noalign{\vskip 2pt}
\hdashline
\noalign{\vskip 3pt}

\textbf{\emph{ParaOmniAgent (Ours)}}
& \textbf{55.2}
& \textbf{52.3} & \textbf{51.9}
& \textbf{54.4} & \textbf{36.1}
& \textbf{59.1}
& \textbf{60.5}
& \textbf{72.5} / \textbf{69.6} & \textbf{39.0} / \textbf{40.8} \\

$\Delta$ \textit{over Baseline}
& +10.7
& +8.0 & +8.8
& +14.1 & +14.0
& +2.2
& +12.5
& +6.7 / +7.9 & +13.6 / +18.9 \\
\bottomrule
\end{tabular}%
}
\label{tab:main-avbench}
\vspace{-4mm}
\end{table*}

\vspace{0.2em}
\noindent \textbf{Joint Policy Optimization.}
We jointly optimize main-agent decision-making and sub-agent perception during reinforcement learning.
As shown in \cref{fig-rl}, for each rollout group, we compute mean-centered main-agent advantages $A_i$ from the final rewards.
We extend this learning signal to delegated perception through selective advantage inheritance.
Each selected sub-agent report is assigned the same advantage as its parent main-agent trajectory:
\begin{equation}
A_{i,k,j}^{\mathrm{sub}} = A_i,
\qquad (k,j)\in\mathcal{S}_i,
\label{eq:advantage_inheritance}
\end{equation}
where $\mathcal{S}_i$ indexes the selected sub-agent calls in $\tau_i$.
This assignment couples sub-agent optimization to the parent task outcome without requiring separately defined subtask rewards.
The joint objective is
\begin{equation}
\mathcal{L}_{\mathrm{JMS\text{-}GSPO}}(\theta)
=
\mathcal{L}_{\mathrm{GSPO}}^{\mathrm{main}}(\theta)
+
\lambda_{\mathrm{sub}}\,
\mathcal{L}_{\mathrm{GSPO}}^{\mathrm{sub}}(\theta).
\label{eq:joint_gspo}
\end{equation}
Both losses update the shared policy parameters $\theta$, with $\lambda_{\mathrm{sub}} = 0.1$ controlling the contribution of sub-agent optimization.
Finally, to reduce the risk of attributing downstream main-agent errors to sub-agent perception, we retain only sub-agent reports whose parent trajectories produce correct final answers and have positive advantages ($A_i>0$).
We cap each sub-agent training batch at 128 reports.

\section{Experimental Results}
\label{sec:exp}

\subsection{Evaluation Setups and Implementation Details}
\textbf{Benchmarks.}
We evaluate our agent and other comparison models on four main reasoning tasks. \emph{Audio-visual reasoning (AVQA):} OmniVideoBench~\citep{li2026omnivideobench}, WorldSense~\citep{hong2026worldsense}, and OmniCompass-AV (MCQ)~\cite{liu2026omnicompass}. \emph{Long audio-visual reasoning (L-AVQA):} LVOmniBench~\cite{tao2026lvomnibench}, VideoOdyssey-AV~\cite{he2026videoodyssey}, VideoMME-V2~\cite{fu2026video}. \emph{Temporal grounding:} OmniCompass-AV (TG)~\cite{liu2026omnicompass}. \emph{Video reasoning:} VideoMME~\cite{fu2025video}, VideoOdyssey-V~\cite{he2026videoodyssey}, LVBench~\cite{wang2025lvbench}, VideoZeroBench~\cite{meng2026videozerobench}.
Our evaluation spans video durations ranging from several minutes to four hours across diverse task categories, aiming to comprehensively validate the effectiveness of the proposed agentic framework.

\vspace{0.2em}
\noindent \textbf{Implementation Details.}
During ParaOmniAgent reasoning, we allow up to 5 parallel sub-agent tool calls and limit each visual tool call to 128 frames.
For \texttt{Get\_Audio} and \texttt{Get\_Clip}, we limit the duration of the returned media to 20 and 10 minutes per call, respectively.
We define three resolution levels, low, medium, and high, with maximum pixel counts of 131,072, 262,144, and 786,432, respectively.
The model selects tools and their parameter values within these predefined limits.
All settings are applied to both the main agent and the sub-agent.
For agent operationalization, we use Qwen3.5-Omni-Flash as the base model.
We perform supervised fine-tuning for 4 epochs on 32 NVIDIA A100 GPUs using a learning rate of $10^{-6}$.
For agentic RL training, we specifically select QA pairs that the model did not consistently answer correctly across repeated best-of-$N$ sampling trials.
We optimize the model for 72 steps with a group size of 8 and a constant learning rate of $3 \times 10^{-7}$.
We use a global batch size of 512 across 64 NVIDIA H100 GPUs.
For the hyperparameters, we use $B=0.02$, $\beta=1$, and $\alpha=0.1$.
\cref{fig:loss-reward} shows the training curves for the SFT and RL stages.

\begin{figure*}[t]
\centering
\captionsetup{font={small}, skip=0pt}
\includegraphics[width=1\linewidth]{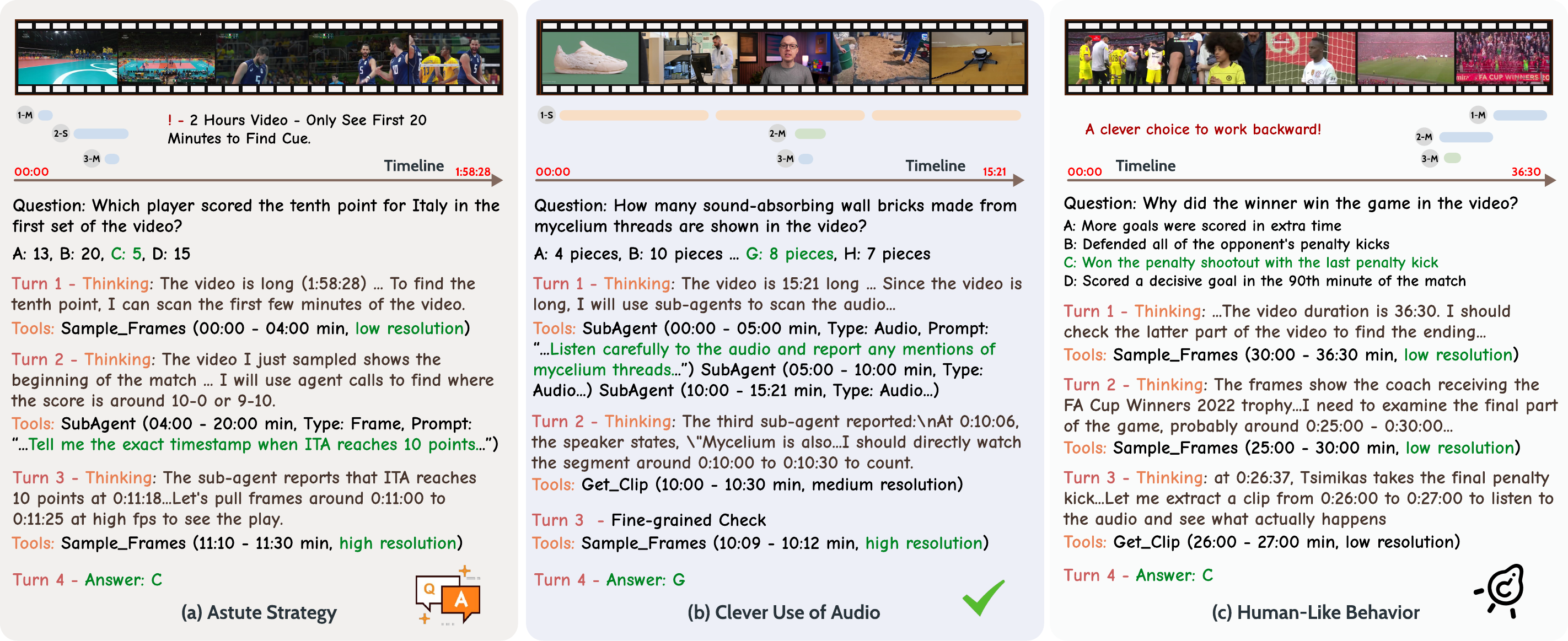}
\vspace{-2mm}
\caption{
\textbf{Interesting Showcases of ParaOmniAgent.}
ParaOmniAgent exhibits diverse and adaptive reasoning behaviors.
These qualitative examples demonstrate that our agent dynamically formulates query-specific exploration strategies, executes targeted tool invocations, and balances evidentiary demands against token budget by modulating spatial resolution and frame sampling rate (FPS).
Furthermore, it demonstrates human-like deductive decision-making across complex multimodal scenarios.
}

\label{fig-example-main}
\vspace{-4mm}
\end{figure*}

\subsection{Main Results}

\noindent \textbf{Audio-Video Understanding and Reasoning.}
\cref{tab:main-avbench} compares ParaOmniAgent with representative OmniLLMs on six benchmarks for joint audio-visual perception and reasoning. 
ParaOmniAgent achieves \emph{state-of-the-art performance} among the evaluated agentic and static models.
In particular, ParaOmniAgent outperforms other agentic models on long video comprehension tasks. 
Compared with the end-to-end baseline, it achieves accuracy gains of 10.7, 14.1, and 12.5 percentage points on LVOmniBench, VideoMME-V2, and VideoOdyssey, respectively. 
These results suggest that ParaOmniAgent can effectively balance direct perception with subtask delegation for audio-visual reasoning over long videos.
Notably, on the temporal grounding task (TG), ParaOmniAgent achieves particularly pronounced gains—surpassing leading proprietary models such as Gemini-3.1-Pro and MiMO-V2.6-Pro, while closely approaching the performance of Gemini-4-Argon.
This result further underscores the efficacy of our proposed agentic architecture and joint optimization design.

\vspace{0.2em}
\noindent \textbf{Video Understanding and Reasoning.}
We further evaluate ParaOmniAgent on general video understanding benchmarks (\cref{tab:main-lvbench}), where queries predominantly target fine-grained, vision-only details.
Here, ParaOmniAgent similarly achieves strong performance among the evaluated agentic and static models, consistently outperforming the end-to-end baseline model.
In particular, it excels on demanding long-form video understanding benchmarks, such as LVBench and VideoOdyssey-V.
Additionally, ParaOmniAgent attains a score of 14.0 on VideoZero, once again surpassing the proprietary MiMO-V2.6-Pro model.
Overall, these comprehensive evaluations validate the versatility and effectiveness of ParaOmniAgent across purely visual reasoning regimes.

\subsection{Interesting Case}
\begin{table}[t]
\centering
\renewcommand{\arraystretch}{1.2}
\setlength{\tabcolsep}{3pt}
\caption{
\textbf{Main results on video understanding benchmarks.}
We further evaluate ParaOmniAgent on four benchmarks for video understanding.
We report results separately for the subset of videos longer than 30 minutes in VideoMME.
VideoZeroBench results correspond to Level 3.
\textbf{Boldface} and \underline{underlining} indicate the best and second-best results, respectively, among agentic and static models.
$\Delta$ denotes the performance gain relative to the Qwen3.5-Omni-Flash end-to-end baseline.
}
\vspace{-2mm}
\resizebox{\linewidth}{!}{%
\begin{tabular}{l *{5}{c}}
\toprule
\multirow{2}{*}{\textbf{Model}}
& \multicolumn{2}{c}{\textbf{VideoMME}}
& \textbf{LVBench}
& \textbf{VideoOdyssey-V}
& \textbf{VideoZero} \\

\cmidrule(lr){2-3}
\cmidrule(lr){4-4}
\cmidrule(lr){5-5}
\cmidrule(lr){6-6}

& ALL & Long & Avg. & Avg. & Level 3 \\
\midrule

\emph{Duration}
& 0--60 min
& 30--60 min
& 30--140 min
& 60--255 min
& 5-20 min \\
\midrule

\multicolumn{6}{c}{\textbf{\emph{Proprietary Models}}} \\
\midrule

GPT-6-Astra
& \grayrow  84.7 & 78.7 & 67.6 & 60.8 & 24.6 \\

Gemini-4-Argon
& \grayrow 92.8 & 91.3 & 86.2 & 82.3 & 32.8 \\

Gemini-3.1-Pro
& \grayrow 87.7 & 83.7 & 78.5 & 73.5 & 20.6 \\

MiMO-V2.6-Pro
& \grayrow 85.9 & 83.5 & 73.4 & 59.8 & 12.1 \\

\midrule

\multicolumn{6}{c}{\textbf{\emph{Agentic Models}}} \\
\midrule

OmniAgent
& 67.8 & 59.6 & 50.5 & 42.8 & 7.0 \\

OmniReasoner
& 63.4 & 56.0 & 44.1 & 30.3 & 5.8 \\

ParaVT
& 62.1 & -- & 39.8 & -- & -- \\

Open-o3-Video-v2
& 67.2 & 54.4 & 53.7 & 42.4 & \underline{9.4} \\
\midrule

\multicolumn{6}{c}{\textbf{\emph{Static Models}}} \\
\midrule

video-SALMONN-R 2+ 72B
& \underline{79.1} & \underline{73.1} & 56.2 & 42.1 & 9.0 \\

MiniCPM-o 4.5
& 73.0 & 62.2 & 46.9 & 39.7 & 7.2 \\

Realtime-Venus-Omni
& 72.4 & 60.3 & 49.1 & 41.4 & 6.2 \\

Qwen3-Omni
& 72.7 & 60.8 & 46.7 & 38.9 & 7.8 \\

Nemotron-3-Omni
& 78.7 & 69.1 & 53.6 & 43.6 & 7.0 \\

Qwen3.5-Omni-Flash
& 77.6 & \underline{73.1} & \underline{58.7} & \underline{50.2} & 9.2 \\

\noalign{\vskip 2pt}
\hdashline
\noalign{\vskip 3pt}

\textbf{\emph{ParaOmniAgent (Ours)}}
& \textbf{81.8} & \textbf{77.6} & \textbf{69.5} & \textbf{63.6} & \textbf{14.0} \\

$\Delta$ \textit{over Baseline}
& +4.2 & +4.5 & +10.8 & +13.4 & +4.8 \\
\bottomrule
\end{tabular}%

}
\vspace{-5mm}
\label{tab:main-lvbench}
\end{table}

\begin{figure*}[t]
    \centering
    \begin{subfigure}[t]{0.32\linewidth}
        \centering
        \includegraphics[width=\linewidth]{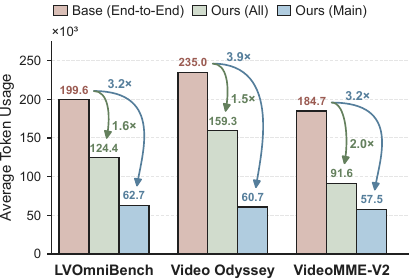}
        \caption{Long Audio-Visual Reasoning Task}
        \label{fig:token-a}
    \end{subfigure}%
    \hspace{1mm}
    \begin{subfigure}[t]{0.32\linewidth}
        \centering
        \includegraphics[width=\linewidth]{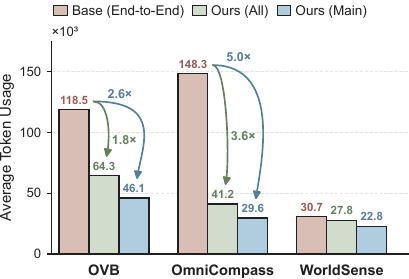}
        \caption{Audio-Visual Reasoning Task}
        \label{fig:token-b}
    \end{subfigure}%
    \hspace{1mm}
    \begin{subfigure}[t]{0.32\linewidth}
        \centering
        \includegraphics[width=\linewidth]{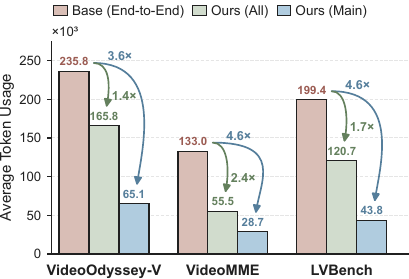}
        \caption{Long Video Reasoning Task}
        \label{fig:token-c}
    \end{subfigure}%
    \vspace{-3mm}
    \caption{
    \textbf{Token Usage Analysis.} 
    We further evaluate the token consumption of the end-to-end baseline and ParaOmniAgent across diverse benchmarks.
    To ensure a rigorous comparison, the total cost reported for our agent includes not only multimodal input tokens but also all generated reasoning and tool-invocation overhead.
    Specifically, \texttt{ALL} denotes the cumulative token expenditure across both the main agent and all delegated sub-agents, whereas \texttt{Main} isolates the token consumption of the main agent alone.
    The results show that ParaOmniAgent achieves superior reasoning performance while using substantially fewer tokens.
    }
    \label{fig:token-use-analyses}
    \vspace{-4mm}
\end{figure*}

\label{sec:exp-case-ana}
Empowered by the proposed agentic framework and paradigm, ParaOmniAgent exhibits \emph{interesting, diverse, and adaptive} reasoning behaviors, three of which are illustrated in \cref{fig-example-main}.
\textbf{(a):} The agent first analyzes the query and initiates a coarse temporal scan from the beginning of the long-form video.
It localizes candidate segments and delegates preliminary perception subtasks to parallel sub-agents.
Subsequently, the main agent invokes direct perception to closely examine pivotal segments, \emph{dynamically adjusting spatial resolutions} to meet its evolving evidentiary demands. 
Ultimately, the agent derives the correct answer after only traversing 20 minutes of a 2-hour-long video.
\textbf{(b):} Consistent with prior findings~\cite{tao2025omniagent}, audio serves as an information-dense yet token-efficient modality; strategically leveraging auditory cues can significantly reduce context overhead in appropriate scenarios.
As illustrated, ParaOmniAgent first localizes candidate intervals via parallel audio-based sub-agent delegations, and subsequently performs fine-grained visual perception for verification.
\textbf{(c):} Furthermore, we observe that ParaOmniAgent exhibits \emph{backward temporal search behaviors}.
Given the query, the model strategically opts to \emph{work backward} from the end of the video to progressively pinpoint critical moments, synergizing auditory and visual evidence for joint reasoning.

\begin{table}[t]
\centering
\renewcommand{\arraystretch}{1.2}
\setlength{\tabcolsep}{3pt}
\caption{
\textbf{Component Ablation Study.}
We compare the performance achieved over the baseline model across agentic SFT and JMS-GSPO training stages, and compare against vanilla GSPO to validate the efficacy of our joint optimization algorithm.
(\texttt{F}) means sub-agent parameters remain fixed, and (\texttt{R}) means sub-agent parameters are synchronously updated alongside the main agent.
}
\vspace{-2mm}
\resizebox{\columnwidth}{!}{%
\begin{tabular}{l *{4}{c}}
\toprule
\multirow{2}{*}{\textbf{Method}}
& \textbf{VideoMME}
& \textbf{LVOmniBench}
& \textbf{OmniVideoBench}
& \textbf{VideoOdyssey} \\

\cmidrule(lr){2-2}
\cmidrule(lr){3-3}
\cmidrule(lr){4-4}
\cmidrule(lr){5-5}

& Long & Avg. & Long & AV \\
\midrule

Qwen3.5-Omni-Flash
& 73.1 & 44.5 & 43.1 & 48.0 \\

\hspace{1em}+ Agentic SFT Mixed
& 76.6 & 52.1 & 48.5 & 57.1 \\

\multicolumn{5}{l}{%
  \textit{RL Stage (Initialized from Agentic SFT)}%
} \\

\hspace{1em}+ Vanilla GSPO (F)
& 76.0 & 52.7 & 50.6 & 59.0 \\

\hspace{1em}+ Vanilla GSPO (R)
& 75.9 & 53.0 & 51.4 & 56.2 \\

\hspace{1em}+ \textbf{JMS-GSPO}
& \textbf{77.6}
& \textbf{55.2}
& \textbf{51.9}
& \textbf{60.5} \\
\bottomrule
\end{tabular}%
}
\vspace{-6mm}
\label{tab:abs-rl}
\end{table}

\subsection{Ablation Study and Analyses}
\noindent \textbf{Efficiency Analyses.}
\cref{fig:token-use-analyses} compares the token consumption and accuracy of ParaOmniAgent against the end-to-end baseline across various benchmarks.
Benefiting from active perception, principled tool design, and cost-aware media access, ParaOmniAgent achieves an average accuracy gain of 11.9 percentage points over the end-to-end baseline on LVOmniBench, VideoMME-V2, and LVBench, while reducing total token consumption by 
1.6$\times$, 2.0$\times$, and 1.7$\times$, respectively.
Moreover, when evaluating the main agent's context overhead in isolation, this efficiency advantage becomes even more pronounced, underscoring the effectiveness of offloading heavy perceptual workloads via parallel sub-agent delegation.
Our analysis of reasoning strategy diversity in Section 4.3 further corroborates this finding.
Rather than being constrained to a rigid, single-pattern reasoning paradigm, ParaOmniAgent empowers the model to autonomously use tool calls and parallel sub-agent collaboration, \emph{learning how to strategically inspect videos and adaptively combine auditory and visual evidence}.

\vspace{0.2em}
\noindent \textbf{Effectiveness of Training Paradigms.}
\cref{tab:abs-rl} details the progressive performance gains across the mixed agentic SFT and our JMS-GSPO RL training stages: mixed agentic SFT equips the model with foundational tool-invocation and reasoning capabilities, while subsequent RL substantially boosts performance on demanding long-form video understanding benchmarks.
Furthermore, we compare JMS-GSPO against vanilla GSPO.
Because vanilla GSPO is applied only to main-agent outputs, we evaluate under two mainstream sub-agent weight-handling heuristics: keeping sub-agent parameters frozen (\texttt{F}), or passively syncing them with the main agent's updated weights without direct trajectory optimization (\texttt{R}).
Across multiple benchmarks, JMS-GSPO consistently achieves the highest scores, validating the effectiveness of our end-to-end joint optimization of the main and sub-agent.

\begin{table}[t]
\centering
\caption{
\textbf{Inference Ablation Study.}
Comparison of average inference steps and average inference latency for ParaOmniAgent with and without parallel execution on OmniVideoBench. \texttt{Parallel} denotes the maximum number of concurrent sub-agent invocations.
}
\vspace{-2mm}
\renewcommand{\arraystretch}{1.2}
\setlength{\tabcolsep}{10pt}
\resizebox{\linewidth}{!}{%
\begin{tabular}{lccc}
\toprule
\textbf{Setting} & \textbf{Parallel} & \textbf{Average Steps} & \textbf{Overall Latency (s)} \\
\midrule
Ours w/o Para  & 1 & 10.9 & 237.8 \\
Ours w/ Para & 5 & 7.7 & 161.6 \\
\bottomrule
\end{tabular}
}
\label{tab:comparison_cost}
\vspace{-3mm}
\end{table}

\vspace{0.2em}
\noindent \textbf{Parallel Sub-agent Design.}
To further validate the effectiveness of our parallel sub-agent design, \cref{tab:comparison_cost} compares the agent's inference overhead with and without parallel execution.
The results demonstrate that our parallel execution strategy substantially reduces both inference latency and the average number of reasoning steps.
Furthermore, \cref{fig:token-use-analyses} also shows that incorporating parallel sub-agent delegation yields substantial reductions in context overhead.
Particularly on long-form video understanding benchmarks, synergizing sub-task delegation with direct media acquisition enables ParaOmniAgent to effectively resolve complex queries within a strictly bounded main-agent context.

\section{Conclusion}

In this work, we propose ParaOmniAgent, a native omnimodal agent that integrates active tool calling with parallel sub-agent delegation for complex video understanding.
By retaining directly acquired media for cross-round reasoning and distributing delegated subtasks, the framework enables fine-grained multimodal exploration while managing model context usage.
Our two-stage training paradigm couples mixed agentic SFT with JMS-GSPO to jointly optimize main-agent orchestration and sub-agent perception within a shared backbone.
Extensive experiments across several benchmarks demonstrate consistent accuracy gains and superior token efficiency over end-to-end baselines.

\section*{LLM Usage Statement}

In this work, we used LLMs to inspect the evaluation code for possible implementation errors and to check the manuscript for grammar, clarity, and readability. 
We did not use generative AI tools to develop theoretical models, formulate mathematical claims or proofs, design the research methodology, or make the final interpretation of the results.

{
    \small
    \bibliographystyle{ieeenat_fullname}
    \bibliography{main}

@String(CVPR= {IEEE Conf. Comput. Vis. Pattern Recog.})

@String(ICCV= {Int. Conf. Comput. Vis.})

@String(ECCV= {Eur. Conf. Comput. Vis.})

@String(ICLR = {Int. Conf. Learn. Represent.})

@String(AAAI = {AAAI})

@String(CVPR  = {CVPR})

@String(ICCV  = {ICCV})

@String(ECCV  = {ECCV})

@String(ICLR  = {ICLR})

@article{meng2026videozerobench,
  title={Videozerobench: Probing the limits of video mllms with spatio-temporal evidence verification},
  author={Meng, Jiahao and Tan, Yue and Xu, Qi and Wang, Haochen and Ren, Zhongwei and Liu, Weisong and Wang, Yuhao and Zhang, Renrui and Li, Xiangtai and Duan, Haodong and others},
  journal={arXiv preprint arXiv:2604.01569},
  year={2026}
}

@article{zeng2026video,
  title={Video-o3: Native interleaved clue seeking for long video multi-hop reasoning},
  author={Zeng, Xiangyu and Zhang, Zhiqiu and Zhu, Yuhan and Li, Xinhao and Wang, Zikang and Ma, Changlian and Zhang, Qingyu and Huang, Zizheng and Ouyang, Kun and Jiang, Tianxiang and others},
  journal={arXiv preprint arXiv:2601.23224},
  year={2026}
}

@article{lin2026videoseek,
  title={VideoSeek: Long-Horizon Video Agent with Tool-Guided Seeking},
  author={Lin, Jingyang and Wu, Jialian and Liu, Jiang and Sun, Ximeng and Wang, Ze and Yu, Xiaodong and Luo, Jiebo and Liu, Zicheng and Barsoum, Emad},
  journal={arXiv preprint arXiv:2603.20185},
  year={2026}
}

@article{rawal2024cinepile,
  title={Cinepile: A long video question answering dataset and benchmark},
  author={Rawal, Ruchit and Saifullah, Khalid and Farr{\'e}, Miquel and Basri, Ronen and Jacobs, David and Somepalli, Gowthami and Goldstein, Tom},
  journal={arXiv preprint arXiv:2405.08813},
  year={2024}
}

@inproceedings{xu2026streamingvlm,
  title={Streamingvlm: Real-time understanding for infinite video streams},
  author={Xu, Ruyi and Xiao, Guangxuan and Chen, Yukang and He, Liuning and Peng, Kelly and Lu, Yao and Han, Song},
  booktitle={ICLR},
  year={2026}
}

@inproceedings{geng2025longvale,
  title={Longvale: Vision-audio-language-event benchmark towards time-aware omni-modal perception of long videos},
  author={Geng, Tiantian and Zhang, Jinrui and Wang, Qingni and Wang, Teng and Duan, Jinming and Zheng, Feng},
  booktitle={CVPR},
  year={2025},
}

@article{chen2026scaling,
  title={Scaling rl to long videos},
  author={Chen, Yukang and Huang, Wei and Shi, Baifeng and Hu, Qinghao and Ye, Hanrong and Zhu, Ligeng and Liu, Zhijian and Molchanov, Pavlo and Kautz, Jan and Qi, Xiaojuan and others},
  journal={NeurIPS},
  year={2026}
}

@inproceedings{wang2025lvbench,
  title={Lvbench: An extreme long video understanding benchmark},
  author={Wang, Weihan and He, Zehai and Hong, Wenyi and Cheng, Yean and Zhang, Xiaohan and Qi, Ji and Ding, Ming and Gu, Xiaotao and Huang, Shiyu and Xu, Bin and others},
  booktitle={ICCV},
  year={2025},
}

@inproceedings{fu2025video,
  title={Video-mme: The first-ever comprehensive evaluation benchmark of multi-modal llms in video analysis},
  author={Fu, Chaoyou and Dai, Yuhan and Luo, Yongdong and Li, Lei and Ren, Shuhuai and Zhang, Renrui and Wang, Zihan and Zhou, Chenyu and Shen, Yunhang and Zhang, Mengdan and others},
  booktitle={CVPR},
  year={2025}
}

@article{fu2026video,
  title={Video-MME-v2: Towards the next stage in benchmarks for comprehensive video understanding},
  author={Fu, Chaoyou and Yuan, Haozhi and Dong, Yuhao and Zhang, Yi-Fan and Shen, Yunhang and Hu, Xiaoxing and Li, Xueying and Su, Jinsen and Long, Chengwu and Xie, Xiaoyao and others},
  journal={arXiv preprint arXiv:2604.05015},
  year={2026}
}

@article{liu2026omnicompass,
  title={OmniCompass: A Holistic Benchmark for Omni-Modal Video Grounding and Understanding},
  author={Liu, Xuyang and Wang, Shihao and Wei, Xinyu and Li, Minghan and Wang, Zeqing and Yang, Zuhao and Wen, Zichen and Zhang, Lei},
  journal={arXiv preprint arXiv:2610.18829},
  year={2026}
}

@inproceedings{chen2025lvagent,
  title={Lvagent: Long video understanding by multi-round dynamical collaboration of mllm agents},
  author={Chen, Boyu and Yue, Zhengrong and Chen, Siran and Wang, Zikang and Liu, Yang and Li, Peng and Wang, Yali},
  booktitle={ICCV},
  year={2025},
}

@inproceedings{long2026seeing,
  title={Seeing, listening, remembering, and reasoning: A multimodal agent with long-term memory},
  author={Long, Lin and He, Yichen and Ye, Wentao and Pan, Yiyuan and Lin, Yuan and Li, Hang and Zhao, Junbo and Li, Wei},
  booktitle={ICLR},
  year={2026}
}

@inproceedings{tao2025dycoke,
  title={Dycoke: Dynamic compression of tokens for fast video large language models},
  author={Tao, Keda and Qin, Can and You, Haoxuan and Sui, Yang and Wang, Huan},
  booktitle={CVPR},
  year={2025},
}

@inproceedings{qu2025does,
  title={Does your vision-language model get lost in the long video sampling dilemma?},
  author={Qu, Tianyuan and Tang, Longxiang and Peng, Bohao and Yang, Senqiao and Yu, Bei and Jia, Jiaya},
  booktitle={ICCV},
  year={2025},
}

@inproceedings{tang2026tspo,
  title={Tspo: Temporal sampling policy optimization for long-form video language understanding},
  author={Tang, Canhui and Han, Zifan and Sun, Hongbo and Zhou, Sanping and Zhang, Xuchong and Wei, Xin and Yuan, Ye and Zhang, Huayu and Xu, Jinglin and Sun, Hao},
  booktitle={AAAI},
  year={2026}
}

@article{tang2025adaptive,
  title={Adaptive Keyframe Sampling for Long Video Understanding},
  author={Tang, Xi and Qiu, Jihao and Xie, Lingxi and Tian, Yunjie and Jiao, Jianbin and Ye, Qixiang},
  journal={arXiv preprint arXiv:2502.21271},
  year={2025}
}

@article{han2026omni2web,
  title={Omni2Web: Benchmarking Audiovisual Website Development},
  author={Han, Minghao and Xing, Zhenghao and Cheng, Xize and Wang, Yuxuan and Lin, Junming and Wang, Ling and Yan, Yinsong and Chu, Yunfei and Yang, Qize and Xu, Jin},
  journal={arXiv preprint arXiv:2609.23417},
  year={2026}
}

@article{lin2026omnireasoning,
  title={OmniReasoning: Pushing the Limits of Audio-Visual Joint Reasoning},
  author={Lin, Junming and Wang, Yuxuan and Lei, Zhenxin and Liu, Yuxin and Liu, Ruixun and Yan, Yinsong and Wang, Ling and Han, Minghao and Chu, Yunfei and Lei, Shun and others},
  journal={arXiv preprint arXiv:2609.39490},
  year={2026}
}

@article{yan2026omni,
  title={Omni-InteractScope: Benchmarking Proactive and Agentic Interaction in Continuous Omnimodal Streams},
  author={Yan, Yinsong and Wang, Ling and Wang, Yuxuan and Yang, Yifan and Xu, Ruiyang and Lin, Junming and Chen, Qi and Gao, Meng and Han, Minghao and Chu, Yunfei and others},
  journal={arXiv preprint arXiv:2610.35439},
  year={2026}
}

@article{zhao2026realtime,
  title={{Realtime-Venus}: A full-duplex interaction system with asynchronous delegation},
  author={{Venus Team(Ant Group), Tsinghua University}},
  journal={arXiv preprint arXiv:2609.13814},
  year={2026}
}

@article{zhang2026deep,
  title={Deep video discovery: Agentic search with tool use for long-form video understanding},
  author={Zhang, Xiaoyi and Jia, Zhaoyang and Guo, Zongyu and Li, Jiahao and Li, Bin and Li, Houqiang and Lu, Yan},
  journal={NeurIPS},
  year={2025}
}

@inproceedings{fan2024videoagent,
  title={Videoagent: A memory-augmented multimodal agent for video understanding},
  author={Fan, Yue and Ma, Xiaojian and Wu, Rujie and Du, Yuntao and Li, Jiaqi and Gao, Zhi and Li, Qing},
  booktitle={ECCV},
  year={2024},
}

@inproceedings{wang2025videotree,
  title={Videotree: Adaptive tree-based video representation for llm reasoning on long videos},
  author={Wang, Ziyang and Yu, Shoubin and Stengel-Eskin, Elias and Yoon, Jaehong and Cheng, Feng and Bertasius, Gedas and Bansal, Mohit},
  booktitle={CVPR},
  year={2025},
}

@inproceedings{yang2025vca,
  title={Vca: Video curious agent for long video understanding},
  author={Yang, Zeyuan and Chen, Delin and Yu, Xueyang and Shen, Maohao and Gan, Chuang},
  booktitle={ICCV},
  year={2025},
}

@inproceedings{ma2025drvideo,
  title={Drvideo: Document retrieval based long video understanding},
  author={Ma, Ziyu and Gou, Chenhui and Shi, Hengcan and Sun, Bin and Li, Shutao and Rezatofighi, Hamid and Cai, Jianfei},
  booktitle={CVPR},
  year={2025},
}

@article{wang2023lifelongmemory,
  title={Lifelongmemory: Leveraging llms for answering queries in long-form egocentric videos},
  author={Wang, Ying and Yang, Yanlai and Ren, Mengye},
  journal={arXiv preprint arXiv:2312.05269},
  year={2023}
}

@inproceedings{wang2024videoagent,
  title={Videoagent: Long-form video understanding with large language model as agent},
  author={Wang, Xiaohan and Zhang, Yuhui and Zohar, Orr and Yeung-Levy, Serena},
  booktitle={ECCV},
  year={2024},
}

@article{zhu2026omnirag,
  title={OmniRAG-Agent: Agentic Omnimodal Reasoning for Low-Resource Long Audio-Video Question Answering},
  author={Zhu, Yifan and Mu, Xinyu and Feng, Tao and Ou, Zhonghong and Gong, Yuning and Luo, Haoran},
  journal={arXiv preprint arXiv:2602.03707},
  year={2026}
}

@article{liu2026videotemp,
  title={VideoTemp-o3: Harmonizing Temporal Grounding and Video Understanding in Agentic Thinking-with-Videos},
  author={Liu, Wenqi and Wang, Yunxiao and Ma, Shijie and Liu, Meng and Su, Qile and Zhang, Tianke and Fan, Haonan and Liu, Changyi and Jiang, Kaiyu and Chen, Jiankang and others},
  journal={arXiv preprint arXiv:2602.07801},
  year={2026}
}

@article{yang2026paravt,
  title={ParaVT: Taming the Tool Prior Paradox for Parallel Tool Use in Agentic Video Reinforcement Learning},
  author={Yang, Zuhao and Zhang, Kaichen and Wang, Sudong and Wu, Keming and Yang, Zhongyu and Li, Bo and Qi, Xiaojuan and Lu, Shijian and Li, Xingxuan and Bing, Lidong},
  journal={arXiv preprint arXiv:2605.20342},
  year={2026}
}

@article{meng2026open,
  title={Open-o3-Video-v2: Seek, Ground, and Reason with Verifiable Spatio-Temporal Evidence},
  author={Meng, Jiahao and Bao, Zhongyuan and Tan, Yue and Wen, Haiquan and Zhang, Renrui and Wang, Anna and Li, Jason and Fu, Yanwei and Tong, Yunhai and Yang, Ming-Hsuan},
  journal={arXiv preprint arXiv:2610.17656},
  year={2026}
}

@article{wang2026omniseek,
  title={OmniSeek: Native Tool Integration for Multi-turn Audio-Visual Reasoning},
  author={Wang, Haibo and Mu, Jiteng and Li, Jialu and Yi, Jingru and Xiong, Yuanjun and Zhang, Jianming and Huang, Lifu and Xu, Mingze},
  journal={arXiv preprint arXiv:2610.02181},
  year={2026}
}

@inproceedings{ding2026videozoomer,
  title={Videozoomer: Reinforcement-learned temporal focusing for long video reasoning},
  author={Ding, Yang and Lai, Xin and Zhang, Yizhen and Li, Wei and Chu, Ruihang and Yang, Yujiu},
  booktitle={ICML},
  volume={2026},
  year={2026}
}

@article{rasheed2025video,
  title={Video-com: Interactive video reasoning via chain of manipulations},
  author={Rasheed, Hanoona and Zumri, Mohammed and Maaz, Muhammad and Yang, Ming-Hsuan and Khan, Fahad Shahbaz and Khan, Salman},
  journal={arXiv preprint arXiv:2511.23477},
  year={2025}
}

@article{shen2025zoom,
  title={Zoom-zero: Reinforced coarse-to-fine video understanding via temporal zoom-in},
  author={Shen, Xiaoqian and Chen, Min-Hung and Wang, Yu-Chiang Frank and Elhoseiny, Mohamed and Hachiuma, Ryo},
  journal={arXiv preprint arXiv:2512.14273},
  year={2025}
}

@inproceedings{yang2026longvt,
  title={Longvt: Incentivizing" thinking with long videos" via native tool calling},
  author={Yang, Zuhao and Wang, Sudong and Zhang, Kaichen and Wu, Keming and Leng, Sicong and Zhang, Yifan and Li, Bo and Qin, Chengwei and Lu, Shijian and Li, Xingxuan and others},
  booktitle={CVPR},
  year={2026}
}

@inproceedings{zhang2026thinking,
  title={Thinking with videos: Multimodal tool-augmented reinforcement learning for long video reasoning},
  author={Zhang, Haoji and Gu, Xin and Li, Jiawen and Ma, Chixiang and Bai, Sule and Zhang, Chubin and Zhang, Bowen and Zhou, Zhichao and He, Dongliang and Tang, Yansong},
  booktitle={CVPR},
  year={2026}
}

@article{feng2026visionweave,
  title={VisionWeave: Weaving Elastic Visual Representations as a Native Capability of MLLMs},
  author={Feng, Yuan and Yang, Qize and Chen, Ruizhe and Song, Sibo and He, Haolin and Zhu, Muzhi and Liu, Zihan and Chu, Yunfei and Cheng, Xize and Wang, Yuxuan and others},
  journal={arXiv preprint arXiv:2610.07987},
  year={2026}
}

@article{qiao2026mimo,
  title={MiMo-V2. 6: Scaling reinforcement learning towards self-improvement},
  author={Qiao, Zongming and Hua, Ziyue and Ou, Zirui and Yue, Zihao and Jiang, Zihan and Huang, Zhuo and Chen, Zhiyang and Zheng, Zhixian and Xu, Zhipeng and Ma, Zhengrui and others},
  journal={arXiv preprint arXiv:2610.11959},
  year={2026}
}

@article{li2026video,
  title={video-SALMONN-R $^{3}$: Learning to ReWatch, ReAsk, and ReAnswer for Efficient Video Understanding},
  author={Li, Yixuan and Sun, Guangzhi and Yang, Yudong and Li, Wei and Ma, Zejun and Zhang, Chao},
  journal={arXiv preprint arXiv:2606.24477},
  year={2026}
}

@inproceedings{wang2026earlytom,
    title={EarlyTom: Early Token Compression Completes Fast Video Understanding},
    author={Wang, Hesong and Jin, Xin and Lu, Lu and Li, Chenhaowen and Chen, Jian and Liu, Qiang and Wang, Huan},
    booktitle={CVPR},
    year={2026}
}

@article{xu2025qwen3,
  title={Qwen3-omni technical report},
  author={Xu, Jin and Guo, Zhifang and Hu, Hangrui and Chu, Yunfei and Wang, Xiong and He, Jinzheng and Wang, Yuxuan and Shi, Xian and He, Ting and Zhu, Xinfa and others},
  journal={arXiv preprint arXiv:2509.17765},
  year={2025}
}

@article{cui2026minicpm,
  title={Minicpm-o 4.5: Towards real-time full-duplex omni-modal interaction},
  author={Cui, Junbo and Xu, Bokai and Wang, Chongyi and Yu, Tianyu and Sun, Weiyue and Xu, Yingjing and Wang, Tianran and He, Zhihui and Ma, Wenshuo and Cai, Tianchi and others},
  journal={arXiv preprint arXiv:2604.27393},
  year={2026}
}

@article{ye2025omnivinci,
  title={OmniVinci: Enhancing Architecture and Data for Omni-Modal Understanding LLM},
  author={Ye, Hanrong and Yang, Chao-Han Huck and Goel, Arushi and Huang, Wei and Zhu, Ligeng and Su, Yuanhang and Lin, Sean and Cheng, An-Chieh and Wan, Zhen and Tian, Jinchuan and others},
  journal={arXiv preprint arXiv:2510.15870},
  year={2025}
}

@article{deshmukh2026nemotron,
  title={Nemotron 3 nano omni: Efficient and open multimodal intelligence},
  author={Deshmukh, Amala Sanjay and Chumachenko, Kateryna and Rintamaki, Tuomas and Le, Matthieu and Poon, Tyler and Taheri, Danial Mohseni and Karmanov, Ilia and Liu, Guilin and Seppanen, Jarno and Goel, Arushi and others},
  journal={arXiv preprint arXiv:2604.24954},
  year={2026}
}

@article{zheng2025group,
  title={Group sequence policy optimization},
  author={Zheng, Chujie and Liu, Shixuan and Li, Mingze and Chen, Xiong-Hui and Yu, Bowen and Gao, Chang and Dang, Kai and Liu, Yuqiong and Men, Rui and Yang, An and others},
  journal={arXiv preprint arXiv:2507.18071},
  year={2025}
}

@article{team2026qwen3,
  title={Qwen3. 5-omni technical report},
  author={Team, Qwen},
  journal={arXiv preprint arXiv:2604.15804},
  year={2026}
}

@article{tang2025video,
  title={video-SALMONN 2: Caption-Enhanced Audio-Visual Large Language Models},
  author={Tang, Changli and Li, Yixuan and Yang, Yudong and Zhuang, Jimin and Sun, Guangzhi and Li, Wei and Ma, Zejun and Zhang, Chao},
  journal={arXiv preprint arXiv:2506.15220},
  year={2025}
}

@article{team2025longcat,
  title={Longcat-flash-omni technical report},
  author={Team, Meituan LongCat and Wang, Bairui and Xiao, Bin and Zhang, Bo and Rong, Bolin and Chen, Borun and Wan, Chang and Zhang, Chao and Huang, Chen and Chen, Chen and others},
  journal={arXiv preprint arXiv:2511.00279},
  year={2025}
}

@article{minimind-o-report,
    title   = {MiniMind-O Technical Report: An Open Small-Scale Speech-Native Omni Model}, 
    author  = {Jingyao Gong},
    journal = {arXiv preprint arXiv:2605.03937},
    year    = {2026}
}

@article{xu2025qwen2,
  title={Qwen2. 5-omni technical report},
  author={Xu, Jin and Guo, Zhifang and He, Jinzheng and Hu, Hangrui and He, Ting and Bai, Shuai and Chen, Keqin and Wang, Jialin and Fan, Yang and Dang, Kai and others},
  journal={arXiv preprint arXiv:2503.20215},
  year={2025}
}

@article{fu2025vita,
  title={Vita-1.5: Towards gpt-4o level real-time vision and speech interaction},
  author={Fu, Chaoyou and Lin, Haojia and Wang, Xiong and Zhang, Yi-Fan and Shen, Yunhang and Liu, Xiaoyu and Cao, Haoyu and Long, Zuwei and Gao, Heting and Li, Ke and others},
  journal={arXiv preprint arXiv:2501.01957},
  year={2025}
}

@article{li2025baichuan,
  title={Baichuan-omni-1.5 technical report},
  author={Li, Yadong and Liu, Jun and Zhang, Tao and Chen, Song and Li, Tianpeng and Li, Zehuan and Liu, Lijun and Ming, Lingfeng and Dong, Guosheng and Pan, Da and others},
  journal={arXiv preprint arXiv:2501.15368},
  year={2025}
}

@article{ai2025ming,
  title={Ming-Omni: A Unified Multimodal Model for Perception and Generation},
  author={AI, Inclusion and Gong, Biao and Zou, Cheng and Zheng, Chuanyang and Zhou, Chunluan and Yan, Canxiang and Jin, Chunxiang and Shen, Chunjie and Zheng, Dandan and Wang, Fudong and others},
  journal={arXiv preprint arXiv:2506.09344},
  year={2025}
}

@article{tong2025interactiveomni,
  title={InteractiveOmni: A Unified Omni-modal Model for Audio-Visual Multi-turn Dialogue},
  author={Tong, Wenwen and Guo, Hewei and Ran, Dongchuan and Chen, Jiangnan and Lu, Jiefan and Wang, Kaibin and Li, Keqiang and Zhu, Xiaoxu and Li, Jiakui and Li, Kehan and others},
  journal={arXiv preprint arXiv:2510.13747},
  year={2025}
}

@article{chen2026omnivideo,
  title={OmniVideo-R1: Reinforcing Audio-visual Reasoning with Query Intention and Modality Attention},
  author={Chen, Zhangquan and Tao, Jiale and Li, Ruihuang and Hu, Yihao and Chen, Ruitao and Yang, Zhantao and Yu, Xinlei and Jing, Haodong and Zhang, Manyuan and Shao, Shuai and others},
  journal={arXiv preprint arXiv:2602.05847},
  year={2026}
}

@article{shao2025survey,
  title={A survey of token compression for efficient multimodal large language models},
  author={Shao, Kele and Tao, Keda and Zhang, Kejia and Feng, Sicheng and Cai, Mu and Shang, Yuzhang and You, Haoxuan and Qin, Can and Sui, Yang and Wang, Huan},
  journal={arXiv preprint arXiv:2507.20198},
  year={2025}
}

@article{thinkingmachines2026interactionmodels,
author={{Thinking Machines Lab}},
title={Interaction Models: A Scalable Approach to Human-AI Collaboration},
journal={Thinking Machines Lab: Connectionism},
year={2026},
month={May},
note={\url{https://thinkingmachines.ai/blog/interaction-models/}},
doi={10.64434/tml.20260511}
}

@article{chen2026omnireasoner,
  title={OmniReasoner: Thinking with Long Audio-Video via Native Tool Use},
  author={Chen, Yu and Li, Caorui and Xiong, Ziyu and Wang, Yidong and Gao, Mingqi and Liu, Shuman and Liu, Biao and Yang, Chunfeng and Zeng, Anxiang and Zhang, Haibo and others},
  journal={arXiv preprint arXiv:2607.19339},
  year={2026}
}

@article{tao2025omniagent,
  title={OmniAgent: Audio-Guided Active Perception Agent for Omnimodal Audio-Video Understanding},
  author={Tao, Keda and Du, Wenjie and Yu, Bohan and Wang, Weiqiang and Liu, Jian and Wang, Huan},
  journal={arXiv preprint arXiv:2512.23646},
  year={2025}
}

@article{tian2026roma,
  title={ROMA: Real-time Omni-Multimodal Assistant with Interactive Streaming Understanding},
  author={Tian, Xueyun and Li, Wei and Xu, Bingbing and Dong, Heng and Wang, Yuanzhuo and Shen, Huawei},
  journal={arXiv preprint arXiv:2601.10323},
  year={2026}
}

@article{tao2025omnizip,
  title={Omnizip: Audio-guided dynamic token compression for fast omnimodal large language models},
  author={Tao, Keda and Shao, Kele and Yu, Bohan and Wang, Weiqiang and Wang, Huan and others},
  journal={arXiv preprint arXiv:2511.14582},
  year={2025}
}

@article{ding2026omnisift,
  title={Omnisift: Modality-asymmetric token compression for efficient omni-modal large language models},
  author={Ding, Yue and Ji, Yiyan and Li, Jungang and Liu, Xuyang and Chen, Xinlong and Wu, Junfei and Li, Bozhou and Zeng, Bohan and Shi, Yang and Guan, Yushuo and others},
  journal={arXiv preprint arXiv:2602.04804},
  year={2026}
}

@inproceedings{hong2026worldsense,
  title={WorldSense: Evaluating Real-world Omnimodal Understanding for Multimodal LLMs},
  author={Hong, Jack and Yan, Shilin and Cai, Jiayin and Jiang, Xiaolong and Hu, Yao and Xie, Weidi},
  booktitle={ICLR},
  year={2026}
}

@inproceedings{li2026omnivideobench,
  title={OmniVideoBench: Towards Audio-Visual Understanding Evaluation for Omni MLLMs},
  author={Li, Caorui and Chen, Yu and Ji, Yiyan and Xu, Jin and Cui, Zhenyu and Li, Shihao and Zhang, Yuanxing and Wang, Wentao and Song, Zhenghao and Zhang, Dingling and He, Ying and Liu, Haoxiang and Wang, Yuxuan and Wang, Qiufeng and Tang, Jiafu and Wu, Zhenhe and Luo, Jiehui and Pan, Zhiyu and Xie, Weihao and Zhang, Chenchen and Wang, Zhaohui and Tian, Jiayi and Wang, Yanghai and Cao, Zhe and Dai, Minxin and Wang, Ke and Wen, Runzhe and Ma, Yinghao and Pan, Yaning and Chang, Sungkyun and Taheri, Termeh and Xia, Haiwen and Plachouras, Christos and Benetos, Emmanouil and Li, Yizhi and Zhang, Ge and Yang, Jian and Peng, Tianhao and Wang, Zili and Liu, Minghao and Peng, Junran and Zhang, Zhaoxiang and Liu, Jiaheng},
  booktitle={ICLR},
  year={2026}
}

@article{tao2026lvomnibench,
  title={LVOmniBench: Pioneering Long Audio-Video Understanding Evaluation for Omnimodal LLMs},
  author={Tao, Keda and Zheng, Yuhua and Xu, Jia and Du, Wenjie and Shao, Kele and Wang, Hesong and Chen, Xueyi and Jin, Xin and Zhu, Junhan and Yu, Bohan and Wang, Weiqiang and Liu, Jian and Qin, Can and Zhang, Yulun and Yang, Ming-Hsuan and Wang, Huan},
  journal={arXiv preprint arXiv:2603.19217},
  year={2026}
}

@article{he2026videoodyssey,
  title={VideoOdyssey: A Benchmark for Ultra-Long-Context and Omni-Modal Video Understanding},
  author={He, Haichen and Zhou, Jiayi and Shang, Sifeng and Hu, Yihan and Zhang, Yuanhan and Zhou, Kaiyang},
  journal={arXiv preprint arXiv:2605.22907},
  year={2026}
}

@article{sun2026omnimem,
  title={OmniMem: Perturbation-aware Memory Compression for Streaming Audio-Visual LLMs},
  author={Sun, Guangzhi and Li, Yixuan and Yang, Yudong and Zhang, Chao},
  journal={arXiv preprint arXiv:2606.07577},
  year={2026}
}

@article{xing2026native,
  title={Native Active Perception as Reasoning for Omni-Modal Understanding},
  author={Xing, Zhenghao and Xu, Ruiyang and Wang, Yuxuan and He, Jinzheng and Ma, Ziyang and Yang, Qize and Chu, Yunfei and Xu, Jin and Lin, Junyang and Fu, Chi-Wing and others},
  journal={arXiv preprint arXiv:2606.19341},
  year={2026}
}

@article{sun2025videosalmonno1,
  title={video-salmonn-o1: Reasoning-enhanced audio-visual large language model},
  author={Sun, Guangzhi and Yang, Yudong and Zhuang, Jimin and Tang, Changli and Li, Yixuan and Li, Wei and Ma, Zejun and Zhang, Chao},
  journal={arXiv preprint arXiv:2502.11775},
  year={2025}
}

@article{zhang2026orchestra,
  title={Orchestra-o1: Omnimodal Agent Orchestration},
  author={Zhang, Fan and Zhang, Vireo and Qian, Shengju and Li, Haoxuan and Wu, Hao and Wu, Jinyang and Zhou, Donghao and Zhu, Zhihong and Lian, Zheng and Wang, Xin and others},
  journal={arXiv preprint arXiv:2606.13707},
  year={2026}
}

@article{bai2026humanomni,
  title={HumanOmni-Speaker: Identifying Who said What and When},
  author={Bai, Detao and Yao, Shimin and Chen, Weixuan and Ma, Zhiheng and Wei, Xihan and Zhou, Jingren},
  journal={arXiv preprint arXiv:2603.21664},
  year={2026}
}
}

\appendix
\clearpage
\setcounter{page}{1}
\maketitlesupplementary

\section{More Analyses and Insights}
\label{sec:appendix_analyses}

\subsection{Tool Usage Analysis}
\begin{figure}[t]
\centering
\captionsetup{font={small}, skip=0pt}
\includegraphics[width=1\linewidth]{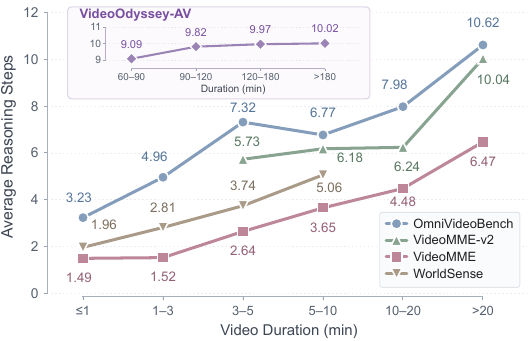}
\vspace{-3mm}
\caption{
\textbf{Average reasoning steps of ParaOmniAgent across video duration.
}
We analyze the relationship between video duration and the average number of tool invocations across multiple benchmarks.
}
\label{fig-toolnum-bench}
\vspace{-3mm}
\end{figure}

Figure~\ref{fig-toolnum-bench} shows the relationship between video duration and tool invocation frequency across diverse tasks, indicating that longer videos generally require more inference steps.
Because all media observations are acquired via explicit tool calls, this upward trend reflects the need for additional exploration rounds to reason over extended temporal horizons.
For short-duration videos, ParaOmniAgent tends to ingest the entire video in a single pass to establish a holistic understanding, an efficient strategy for straightforward queries, whereas more complex, fine-grained queries trigger iterative multi-step exploration.
Crucially, the number of tool invocations does not scale unboundedly with video duration: once ParaOmniAgent deems the accumulated evidence sufficient, it terminates exploration and outputs the final answer, accounting for the plateau observed at longer durations in VideoOdyssey-AV.

\subsection{Video Frame Utilization}
\begin{figure}[t]
\centering
\captionsetup{font={small}, skip=0pt}
\includegraphics[width=1\linewidth]{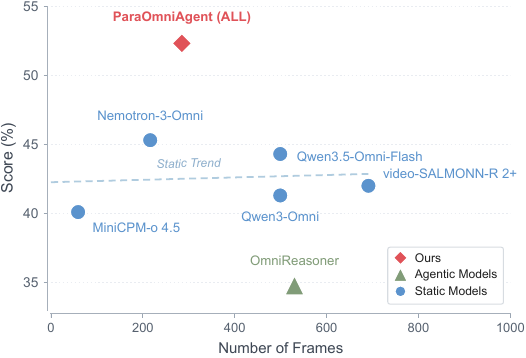}
\vspace{-3mm}
\caption{
\textbf{Frame usage and accuracy on OmniVideoBench.}
ParaOmniAgent achieves 52.3\% accuracy with 285 frames, outperforming Qwen3.5-Omni-Flash by 8.0 percentage points while using 42.9\% fewer frames.
The dashed line shows a least-squares linear fit to the static models.
}
\label{fig-frame}
\vspace{-5mm}
\end{figure}

\cref{fig-frame} compares ParaOmniAgent against static end-to-end models and OmniReasoner on OmniVideoBench in terms of both total sampled frames and accuracy.
Relative to static models, ParaOmniAgent achieves the highest accuracy while consuming substantially fewer frames.
Moreover, compared to the agentic baseline OmniReasoner, ParaOmniAgent demonstrates pronounced advantages in both frame efficiency and reasoning accuracy.
As discussed in \cref{sec:intro}, this stems from the fact that methods like OmniReasoner have to densely pre-scan a fixed set of 512 frames prior to invoking any tools, whereas ParaOmniAgent acquires media strictly on demand, validating the efficacy of our active perception framework and adaptive reasoning design.

\begin{figure*}[t]
\centering
\captionsetup{font={small}, skip=0pt}
\includegraphics[width=1\linewidth]{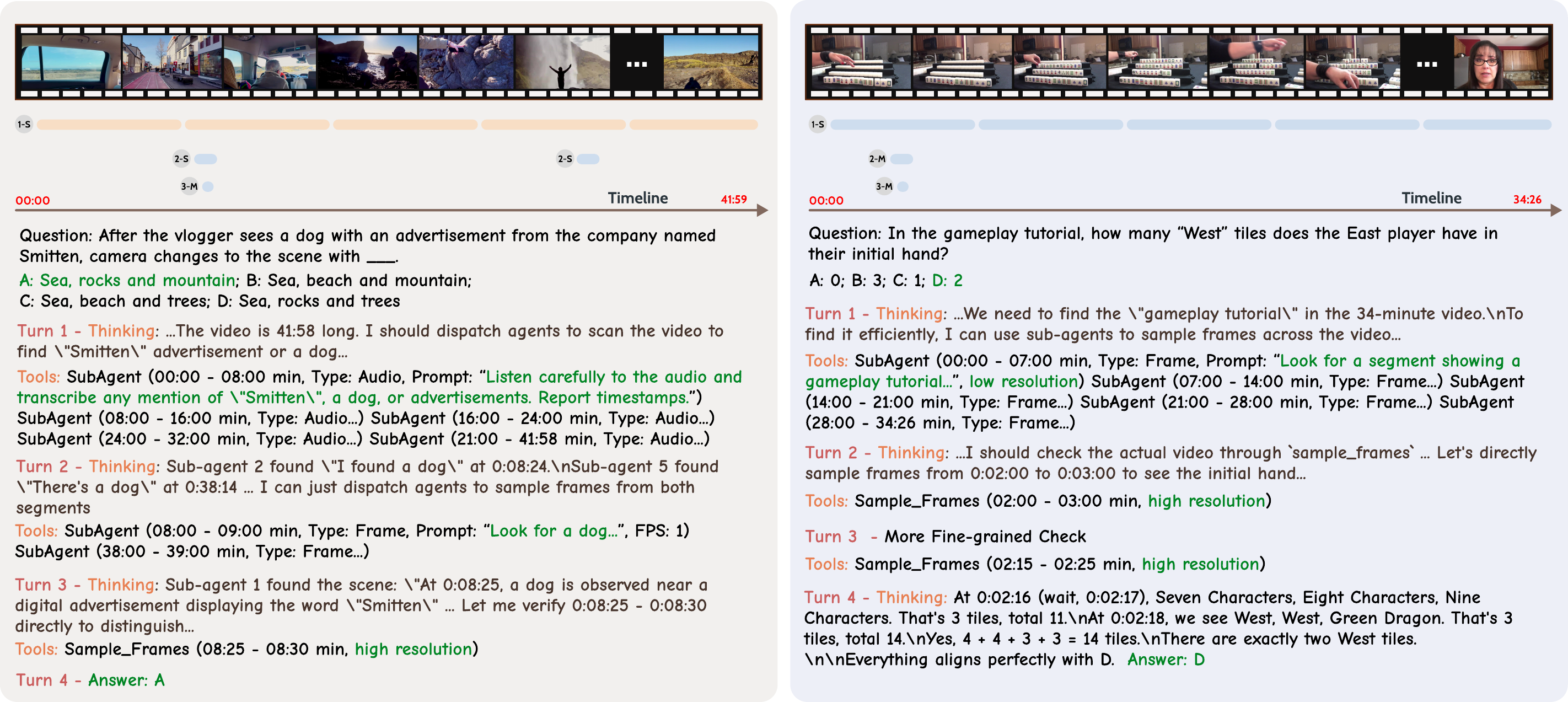}
\vspace{-2mm}
\caption{
\textbf{Interesting Showcases of ParaOmniAgent.}
ParaOmniAgent exhibits diverse and adaptive reasoning behaviors.
These qualitative examples demonstrate that our agent dynamically formulates query-specific exploration strategies, executes targeted tool invocations, and balances evidentiary demands against token budget by modulating spatial resolution and frame sampling rate (FPS).
Furthermore, it demonstrates human-like deductive decision-making across complex multimodal scenarios.
}

\label{fig-example-app}
\vspace{-4mm}
\end{figure*}

\subsection{What is Audio’s Role in Video Reasoning?}
In video reasoning, audio serves two primary functions.
First, as an intrinsic component of video, the auditory stream provides complementary semantic information.
Consequently, on general video understanding benchmarks, even those that are predominantly vision-centric, OmniLLMs consistently outperform when incorporating audio~\cite{xu2025qwen3,team2026qwen3}, reflecting its \emph{informational role}.
Second, prior studies show that audio plays a pivotal role in \emph{event detection and temporal localization} because of its compact, information-dense representation~\cite{tao2025omniagent}.
Thus, strategically leveraging auditory cues can guide the model toward more efficient and accurate reasoning trajectories.
Through our principled tool interface and two-stage training, ParaOmniAgent naturally masters both auditory functions.
As illustrated in Figure 5, Case (c) demonstrates that the agent actively retrieves audio to resolve visual ambiguity when visual evidence alone is insufficient, whereas Case (b) shows the agent strategically leveraging audio cues for rapid temporal localization.
Meanwhile, Case (a) confirms that ParaOmniAgent maintains coherent multi-step deduction in purely visual scenarios.
Together, these behaviors indicate that our agent adapts its tool-invocation trajectory to the specific demands of each query, rather than adhering to a rigid, pre-defined reasoning paradigm.

\section{Discussion and Future Work}

In this work, we establish principled policies for active agentic video understanding and joint optimization strategies, achieving superior token efficiency alongside state-of-the-art reasoning accuracy.
We hope this paradigm inspires further exploration, as agentic multimodal understanding represents a foundational capability for next-generation intelligent productivity and artificial general intelligence.
Given the challenges of ultra-long multimodal sequences, context memory management remains pivotal; incorporating more sophisticated long-term memory mechanisms is a promising avenue for future research.
Meanwhile, further co-optimizing efficiency at both the algorithmic and system levels warrants continued investigation.
Finally, integrating a broader suite of external tools will enable transitioning the model from foundational multimodal understanding to complex real-world applications.

\section{More Detail of Implementation}

For the RL stage, we curate hard training queries from two sources: (i) challenging instances from the SFT data pool that the SFT-trained model repeatedly fails to solve across multiple rollouts, and (ii) held-out complex queries unseen during SFT.
During RL training, trajectories exceeding 72K tokens are masked out to prevent truncated rollouts from destabilizing policy optimization.
Rollouts exhibiting formatting errors, such as malformed tool-call syntax, invalid arguments, or mismatched XML tags, are immediately terminated and assigned a zero reward.
At inference time, we set the maximum number of interaction rounds to 96 with a maximum context window of 256K tokens; notably, thanks to our parallel sub-agent architecture, the average context length of the main agent remains below 64K tokens.
To handle runtime anomalies, our custom Agent Harness automatically executes retries; any samples that remain unresolved after retrying are scored as incorrect (0\%) for open-ended tasks and assigned a random-chance score for multiple-choice questions (MCQs).
For all evaluated agentic baselines, we strictly adhere to their official configurations and prompt templates.

\section{More Cases}

\cref{fig-example-app} presents additional qualitative examples of our ParaOmniAgent, further illustrating the diversity and coherence of its reasoning strategies.

\section{System Prompt of ParaOmniAgent}

We show in \cref{fig:system-prompt} the system prompt used by ParaOmniAgent, which is consistent during both SFT, RL training, and inference.

\begin{figure*}[t]
    \centering
    \begin{promptbox}

You are an audio-video understanding agent. Your goal is to answer questions about videos by inspecting video and audio data through a step-by-step Think-Act-Observe loop.

\#\# Perception Modes

- Direct tool call (sample\_frames / get\_audio / get\_clip): you perceive media directly.

- Agent call: sub-agents analyze in parallel; you receive text summaries only.

- Cannot mix direct tools and agent tools in the same turn.

\#\# Strategy

**Costs and trade-offs:** Each modality has unique strengths. Audio captures speech, dialogue, music, and sound effects efficiently ($\sim 7$ tokens/sec). Frames provide spatial detail, scene composition, and on-screen text (low $\sim 64$, normal $\sim 128$, high $\sim 384$ tokens/frame). Clips combine both for synchronized audio-visual understanding. Choose based on what the question actually asks.

Your thinking also consumes tokens. Be thorough in reasoning but concise in expression -- avoid restating observations you have already noted or repeating the same analysis across turns. State your reasoning once clearly, then act.

**Principles:**

- Every tool call should have a clear purpose -- what information do you need, and which modality delivers it best?

- Choose the right tool for what you actually need to know, not by default habit.

- If one modality fails to yield useful information, adapt.

- When the video is short enough to perceive entirely, do so.

- Before answering, ask: ``Would zooming in or checking another modality change my answer?''

**Tips:**

- Sub-agents scan efficiently but are not always reliable -- they may miss details or drift on timestamps. Use direct perception for precise detail.

- Single-modality evidence can be misleading. Always consider whether audio and visual signals are consistent or contradictory -- cross-modal reflection often reveals gaps that single-modality analysis misses.

- Audio excels at temporal search and speech understanding over large time ranges.

- Frames provide rich detail for visual reasoning.

- get\_clip gives synchronized audio-visual perception for cross-modal alignment. Many questions require seeing and hearing simultaneously to answer correctly (e.g., identifying who is speaking, matching dialogue to on-screen actions).

- Preview at low cost, then high cost for interesting segments.

- Work coarse-to-fine.

- For very long videos, you do NOT need to scan the entire video upfront. You have tool calls available at any time -- gather audio/visual evidence on-demand as your reasoning progresses, focusing on the segments most likely to contain the answer.

\#\# Rules

1. All time parameters use HH:MM:SS format.

2. Do not request the same action and range twice. Re-inspect via different modalities or higher density for NEW details.

3. Base answers on observed evidence, not prior knowledge.

4. If the sub-agent reports a conflict, use direct perception to verify.

    \end{promptbox}
    \vspace{-4mm}
    \caption{
    \textbf{System prompt used by ParaOmniAgent.}
    }
    \label{fig:system-prompt}
    \vspace{-5mm}
\end{figure*}

\end{document}